\documentclass[10pt,twocolumn,letterpaper]{article}

\usepackage[algorithms]{wacv}      
\usepackage[accsupp]{axessibility}

\definecolor{wacvblue}{rgb}{0.21,0.49,0.74}
\usepackage[pagebackref,breaklinks,colorlinks,allcolors=wacvblue]{hyperref}

\def\wacvPaperID{*****} 
\def\confName{WACV}
\def\confYear{2027}

\title{{\normalfont\normalsize\itshape Accepted to the 6th Workshop on Image/Video/Audio Quality Assessment in Computer Vision, VLM and Diffusion Model (WVAQ) at WACV 2027}\\[1.2em]
Frozen-Backbone Adaptation: An Empirical Study of\\Component Substitution in a Pretrained Deraining Network}

\author{
Toyiomfon O. Udoete, Alisha Khan, Sudipa Roy, Judith N. Njoku \! and \! Diksha Shukla\\
University of Wyoming, Laramie, WY, USA\\
{\small\texttt{\{tudoete, akhan9, sroy3, jnjoku, dshukla\} @uwyo.edu
}}}

\usepackage{booktabs}
\usepackage{balance}
\usepackage{multirow}
\usepackage[table]{xcolor}
\usepackage{graphicx}
\usepackage{array}
\begin{document}

\maketitle

\begin{abstract}
Rain degrades the camera images that driving perception relies on, and improving a deraining model usually means retraining it end to end, which is costly. We introduce \textit{Frozen-Backbone Adaptation} (FBA), a parameter-efficient protocol that keeps a pretrained deraining backbone fixed and replaces only a recurring local component with a lightweight adapter. Using RAINet as the frozen backbone, we evaluate convolutional, attention-based, fusion-based, and multi-scale adapters under a shared frozen-backbone protocol. On Rain100L, the Directional, Dynamic Multi-Dilation, and Deformable adapters perform comparably (within 0.07\,dB); deformable adaptation improves PSNR from 37.85\,dB to 39.05\,dB while training only 219K adapter parameters, compared with 2.7M total parameters in the pretrained backbone. Zero-shot transfer and target-domain adaptation on Rain100H and CDD11 show that no single adapter dominates: the best adapter family depends on whether the rain is sparse, dense, or combined with other degradations. Exploratory experiments on OneRestore further examine adapter insertion in a different frozen backbone, while broader cross-backbone validation remains future work. Code: \href{https://github.com/ToyioUdoete/Frozen-Backbone-Adaptation}{https://github.com/ToyioUdoete/Frozen-Backbone-Adaptation}
\end{abstract}

\section{Introduction}

Autonomous vehicles and robots rely on cameras for lane tracking, object detection, and traffic signal recognition \cite{liu2025vision,kim2023lidar}. However, rain streaks obscure scene details, wet-road reflections reduce lane visibility, and water spray disrupts detection \cite{wang2025adversarial,njoku2026omnirestore}. Prior studies have reported substantial degradation in detection performance under adverse conditions \cite{zhang2021adverse} and reduced lane recognition reliability during heavy nighttime rain \cite{jeong2024ldws}. Given the prevalence of rain-related sensing challenges \cite{pao2024lidar}, these effects raise safety concerns, including missed emergency braking and blind-spot errors. This work focuses on image deraining rather than downstream driving tasks.

Recent deraining architectures, such as RAINet \cite{peng2025rainet}, employ multi-stage processing with Global and Local Rain-aware Attention (GLRA) and Dilated Convolutional MLPs (DCMLP) to separate rain from background content. Related approaches explore deformable convolutions for direction-aware rain feature extraction \cite{he2024latent} and knowledge distillation for efficient deployment \cite{zhangKD2025}. However, these studies do not systematically investigate component substitution within a fixed pretrained backbone.

Improving pretrained deraining networks typically requires end-to-end retraining, demanding substantial training data, computational resources, and time. Whether restoration performance can instead be improved by replacing recurring feature-extraction components while preserving the remaining pretrained network remains insufficiently explored. To investigate this, we introduce \textbf{Frozen-Backbone Adaptation (FBA)}, a parameter-efficient protocol for evaluating lightweight component substitutions under frozen-backbone constraints. Using RAINet as the primary backbone, we replace selected components consistently across its 20 Image Decomposition Blocks (IDBs), optimizing only the substituted adapter parameters while keeping the remaining backbone weights fixed.

Our objective is to identify effective adapter designs and examine how their performance varies across adaptation sites, datasets, and training protocols. Our contributions are summarized as follows:
\begin{itemize}
    \item We introduce FBA as a systematic protocol for adapting pretrained deraining networks through lightweight component substitution, isolating adapter effects from backbone retraining and quantifying the reduction in trainable parameters relative to full-network optimization.

    \item We conduct controlled comparisons of convolutional, attention-based, fusion-based, and multi-scale adapters, examining their effectiveness across different adaptation sites within RAINet, transfer settings, and target domains.

    \item We evaluate FBA on Rain100L, Rain100H, and CDD11 under zero-shot transfer and target-domain adaptation, demonstrating its potential to improve pretrained deraining performance while revealing dependencies on degradation characteristics and adaptation protocols.
\end{itemize}

\section{Related Works}

\textbf{Single-Image Deraining}. Single-image deraining has evolved from CNN-based architectures to attention-driven and transformer-inspired designs. Early approaches such as RESCAN~\cite{li2018rescan} employed recurrent processing, dilated convolutions, and squeeze-and-excitation mechanisms to progressively remove rain streaks. Subsequent work demonstrated that modeling spatial relationships between rain streaks and background content through attention improves rain localization and removal~\cite{lin2020ssdnet}. These studies established two key principles: multi-scale contextual modeling and rain-aware feature extraction. Recent multi-scale and context-aware models leverage richer spatial representations for adverse-weather restoration~\cite{10918962}, while OmniRestore~\cite{njoku2026omnirestore} investigates all-in-one image restoration across diverse weather degradations. Benchmark efforts such as the Raindrop Clarity challenge~\cite{ntire2025raindrop} further highlight the importance of robust restoration under real-world conditions. RAINet~\cite{peng2025rainet} formulates deraining as a multi-stage image decomposition problem, combining GLRA with DCMLPs to progressively separate rain from background content. Its strong benchmark performance and repeated modular structure make it an appropriate backbone for studying adaptation under frozen-network constraints.

\textbf{Efficient and Deployable Deraining}. As deraining architectures become increasingly complex, computational efficiency has become an important consideration. Lightweight transformer-based approaches achieve adverse-weather restoration with reduced computational overhead~\cite{huang2025visiontransformer}, while knowledge distillation compresses larger deraining models for deployment~\cite{zhangKD2025}. Although these approaches improve efficiency, they still require retraining or redesigning the target network rather than adapting a pretrained model while keeping its backbone fixed.

\textbf{Parameter-Efficient Adaptation}. Parameter-efficient adaptation has been widely explored in pretrained language and vision models. Adapter-based learning~\cite{houlsby2019parameter} introduces small trainable bottleneck modules into frozen networks, while Low-Rank Adaptation (LoRA)~\cite{hu2022lora} learns low-rank weight updates without modifying pretrained parameters. Related methods similarly aim to preserve pretrained knowledge while minimizing trainable parameters~\cite{jia2022visual,chen2022adaptformer}.

Although these approaches share the goal of efficient adaptation, they differ from the setting considered here. Existing adapter and LoRA methods typically augment pretrained networks through additional trainable pathways or corrective updates. In contrast, FBA replaces a recurring feature-extraction component while leaving the remainder of the network unchanged. Specifically, we substitute the local feature extractor inside GLRA consistently across the frozen RAINet backbone. To the best of our knowledge, whole-component substitution under frozen-backbone constraints has not been systematically investigated for image deraining networks.

\begin{figure*}[!t]
  \centering
  \includegraphics[width= 0.85\linewidth, trim={3cm 8.0cm 4cm 6cm},
    clip]{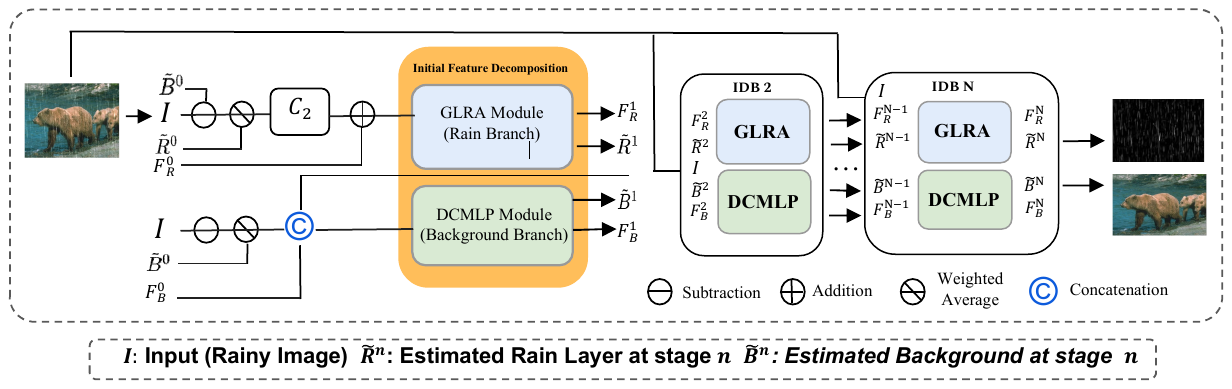}
  \caption{Overview of the RAINet architecture with $N=20$ cascaded
Image Decomposition Blocks (IDBs), redrawn from
\cite{peng2025rainet}. Each IDB refines the rain layer estimate
$\tilde{R}^n$ via GLRA and the clean background estimate $\tilde{B}^n$
via DCMLP across all stages.}
    \label{fig:rainet_overview}
\end{figure*}

\section{Methodology}

\subsection{Problem Formulation}
Given a degraded input image $I \in \mathbb{R}^{H \times W \times 3}$, the goal is to recover a clean background $B$ by estimating the residual rain layer $R$, under the assumption that $I = B + R$. RAINet addresses this through a cascade of $N = 20$ Image Decomposition Blocks (IDBs), which progressively refine the estimates of $B$ and $R$.

Each IDB takes as input the rainy image $I$, the background estimate $\tilde{B}^{n-1}$, the rain estimate $\tilde{R}^{n-1}$, and the feature maps $F^{n-1}_B$ and $F^{n-1}_R$ from the previous stage, and produces updated estimates $\tilde{B}^{n}$, $\tilde{R}^{n}$, $F^{n}_B$, and $F^{n}_R$ for the next stage. The final derained output is $\tilde{B}^{N}$.

The backbone is trained using the L2 loss function applied at every stage:
\begin{equation}
    \mathcal{L} = \frac{1}{N} \sum_{n=1}^{N}
    \left( \|I - B - \tilde{R}^n\|^2 + \|B - \tilde{B}^n\|^2 \right)
    \label{eq:loss}
\end{equation}
where the terms supervise rain estimation and background reconstruction at each stage, respectively.

\begin{figure*}[t]
  \centering
  \includegraphics[width= 0.85\linewidth ]{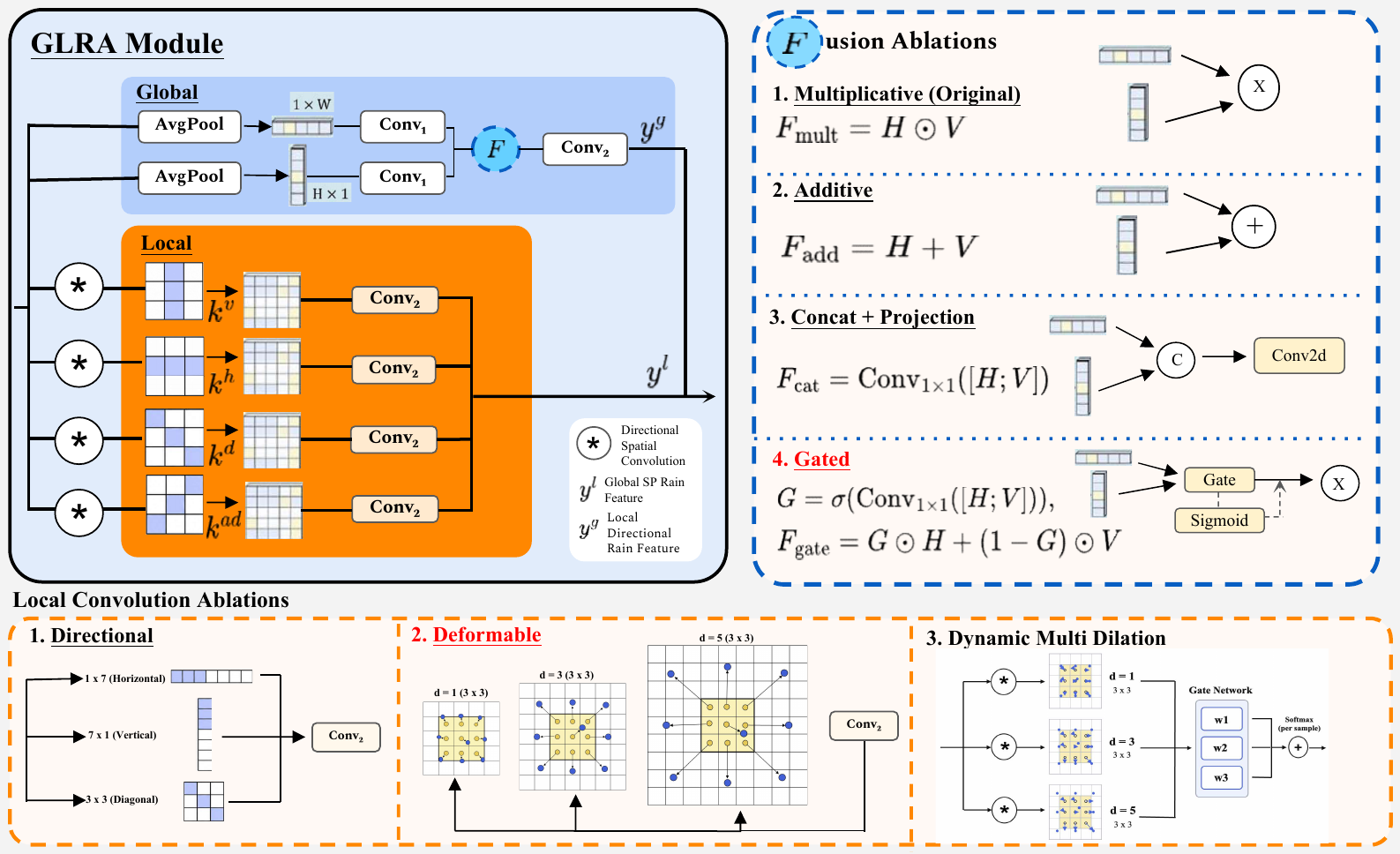}
  \caption{Detailed architecture of the two recurring components used as FBA adaptation sites. (a) The GLRA module combines a global strip-pooling pathway with a local directional feature-extraction pathway and supports alternative fusion strategies. (b) The DCMLP module employs parallel dilated convolutions with dilation rates $D \in {1,3,5}$ followed by Selective Kernel gating. Under FBA, either recurring component can be replaced by a trainable adapter while all remaining backbone parameters remain frozen.}
  \label{fig:glra_dcmlp}
\end{figure*}

\subsection{Frozen-Backbone Adaptation (FBA)} \label{sec:fba}
Let $g_\theta$ denote the pretrained RAINet backbone, parameterized by the full set of weights $\theta$ across all $N=20$ IDB stages. Within $g_\theta$, a recurring feature-processing component $h$ appears at every stage and is interleaved with the remaining stage computation $\phi_n$, which includes the global attention pathway, the DCMLP module, and the residual updates to $\tilde{B}^{n}$ and $\tilde{R}^{n}$. The backbone can therefore be expressed as:
\begin{equation}
    g_\theta(I) = \big( \phi_N \circ h \big) \circ \cdots \circ
    \big( \phi_1 \circ h \big)(I)
    \label{eq:backbone_decomp}
\end{equation}

Under FBA, a recurring component $h$ is selected as the adaptation site and replaced by a candidate adapter $h^{*}$ drawn from the families described in Section~\ref{sec:adapters}. In this work, FBA was instantiated at two adaptation sites: (1) the local directional kernel pathway inside the GLRA module and (2) the dilated-convolution pathway inside the DCMLP module. Writing $\theta_g$ for the frozen backbone parameters and $\theta_h$ for the trainable parameters of the replacement adapter $h^{*}$, optimization is constrained by:

\begin{equation}
    \nabla_{\theta_g} \mathcal{L} = 0, \qquad
    \nabla_{\theta_h} \mathcal{L} \neq 0
    \label{eq:fba_gradient}
\end{equation}

where $\mathcal{L}$ is the reconstruction loss defined in Eq.~\ref{eq:loss}. In practice, this is implemented by setting \texttt{requires\_grad = False} for every parameter in \(\theta_g\), preserving the pretrained backbone during forward passes.

This design serves two purposes. First, any observed changes in PSNR, SSIM, or LPIPS can be attributed primarily to the substituted adapter rather than to backbone adaptation, since the backbone parameters remain fixed throughout training. Second, training only the adapter parameters, ranging from 26K to 722K depending on the candidate design, substantially reduces adaptation cost relative to full-network retraining while preserving the representational capacity of the pretrained backbone. Each of the 20 stages has its own adapter instance; adapter weights are not shared across stages. Reported adapter parameter counts are summed across all 20 stages and exclude the frozen backbone.

\subsection{GLRA Module}

Each RAINet IDB contains GLRA and DCMLP modules. Both modules are encapsulated within Split Action Encapsulation (SAE) blocks that reduce computational cost by splitting the feature channels before the main operation and restoring them afterward through concatenation. Full architectural details are available in \cite{peng2025rainet}.

The GLRA module generates an attention map by combining complementary global and local feature representations. The \emph{global} pathway applies horizontal and vertical strip pooling to capture long-range spatial dependencies and directional context, producing a global attention representation $y^g$. The \emph{local} pathway, which serves as one of the FBA adaptation sites, applies four fixed $3\times3$ directional kernels: vertical ($k^v$), horizontal ($k^h$), diagonal ($k^d$), and anti-diagonal ($k^{ad}$). These kernels generate a local attention representation $y^l$ that emphasizes directional rain structures and nearby spatial interactions.

The global and local representations are concatenated, transformed through a convolutional layer, and converted into an attention mask via a sigmoid activation. The resulting attention mask reweights the input features through a residual attention mechanism:

\begin{equation}
    O_{\text{GLRA}} = x \otimes \sigma_{\text{sig}}
    \left(\text{Conv}_2(y^g \| y^l)\right) + x
    \label{eq:glra}
\end{equation}

where $\otimes$ denotes element-wise multiplication and $\parallel$ denotes channel-wise concatenation. Because the local pathway relies on fixed, hard-coded directional kernels with a limited $3\times3$ receptive field, it provides a natural adaptation site for FBA. We replace this component with alternative trainable adapters.

\subsection{DCMLP Module}

The DCMLP module processes the rain-suppressed features
$I-\tilde{R}^{n}$ using three parallel dilated
$3\times3$ convolution branches with dilation rates
$D\in{1,3,5}$. These branches capture contextual
information at multiple receptive-field scales, enabling the
network to model both local texture and broader structural
patterns.

The outputs of the three branches are combined through a
selective kernel gating mechanism, which adaptively
weights the contribution of each dilation scale based on the
input features. The aggregated representation is then passed
through normalization and a MLP
block with a residual connection:
\begin{equation}
    O_{\text{DCMLP}} = \text{MLP}\left(\text{Norm}(F_{AC})\right) + x
    \label{eq:dcmlp}
\end{equation}
where $F_{AC}$ denotes the feature representation obtained after adaptive Selective Kernel aggregation. The resulting
output contributes to the stage-wise background estimate
$\tilde{B}^{n}$.

The recurring multi-dilation block serves as the second FBA adaptation site.

\subsection{Candidate Adapters} \label{sec:adapters}

We evaluate four adapter families at the GLRA and DCMLP sites. The selected component is replaced across all 20 IDB stages through a single class substitution in the implementation.

\subsubsection{Convolutional Adapters}

We evaluate three alternatives to the fixed $3\times3$ directional kernels in GLRA:

\begin{itemize}
    \item \textbf{Directional Dilations.} The fixed kernels are replaced with longer directional filters ($1\times7$, $7\times1$, and diagonal $3\times3$), increasing directional context while retaining fixed, non-adaptive weights.

    \item \textbf{Deformable Convolutions.} The local pathway is replaced with deformable convolutions using dilation rates $D\in\{1,3,5\}$, enabling spatially adaptive sampling that follows the geometry of rain streaks.

    \item \textbf{Dynamic Multi-Dilation.} Using the same dilation rates, a lightweight gating network adaptively combines the multi-scale branches through image-level weighting rather than per-pixel deformation.
\end{itemize}

\subsubsection{Attention and Fusion Adapters}

We also evaluate four strip-fusion strategies and three attention mechanisms in GLRA's global pathway.

\textbf{Strip Fusion.} The original GLRA combines horizontal and vertical strip features through element-wise multiplication. We compare this with four learnable alternatives:
\begin{itemize}
    \item \textbf{Additive Fusion}, which directly sums the strip features.
    \item \textbf{Concatenation Fusion}, which concatenates the features followed by a $3\times3$ convolution.
    \item \textbf{Gated Fusion}, which learns an adaptive weighting between the horizontal and vertical representations using a lightweight gating module.
    \item \textbf{Residual Gated Fusion}, which uses the gated strip representation to predict a sigmoid mask that reweights the input features, adds the input back through an identity residual, and applies a LeakyReLU, $O = \text{LReLU}\big(x + \sigma_{\text{sig}}(\text{Conv}(g(s_h, s_v))) \otimes x\big)$. The residual path preserves the pretrained features when the learned gate is uninformative.
\end{itemize}

\textbf{Attention Mechanisms.} We further replace strip pooling with three widely used attention modules:
\begin{itemize}
    \item \textbf{Channel Attention}, which performs channel-wise feature recalibration.
    \item \textbf{Self-Attention}, which models global spatial interactions.
    \item \textbf{Swin-Style Window Attention}, which performs local window-based self-attention with reduced computational cost.
\end{itemize}

\subsubsection{Multi-Scale Adapter}

We evaluate a multi-scale Zoom-GLRA adapter that replaces the entire GLRA module. Zoom-GLRA processes features through three complementary branches: a fine-scale ($3\times3$), a mid-scale ($7\times7$), and a global strip-pooling branch. Their outputs are adaptively fused through a lightweight gating mechanism before being added to the residual connection.

 \begin{figure}[h]
  \raggedright
  \includegraphics[width=1.20\linewidth,  trim={1.5cm 2.0cm 0 2cm},
    clip]{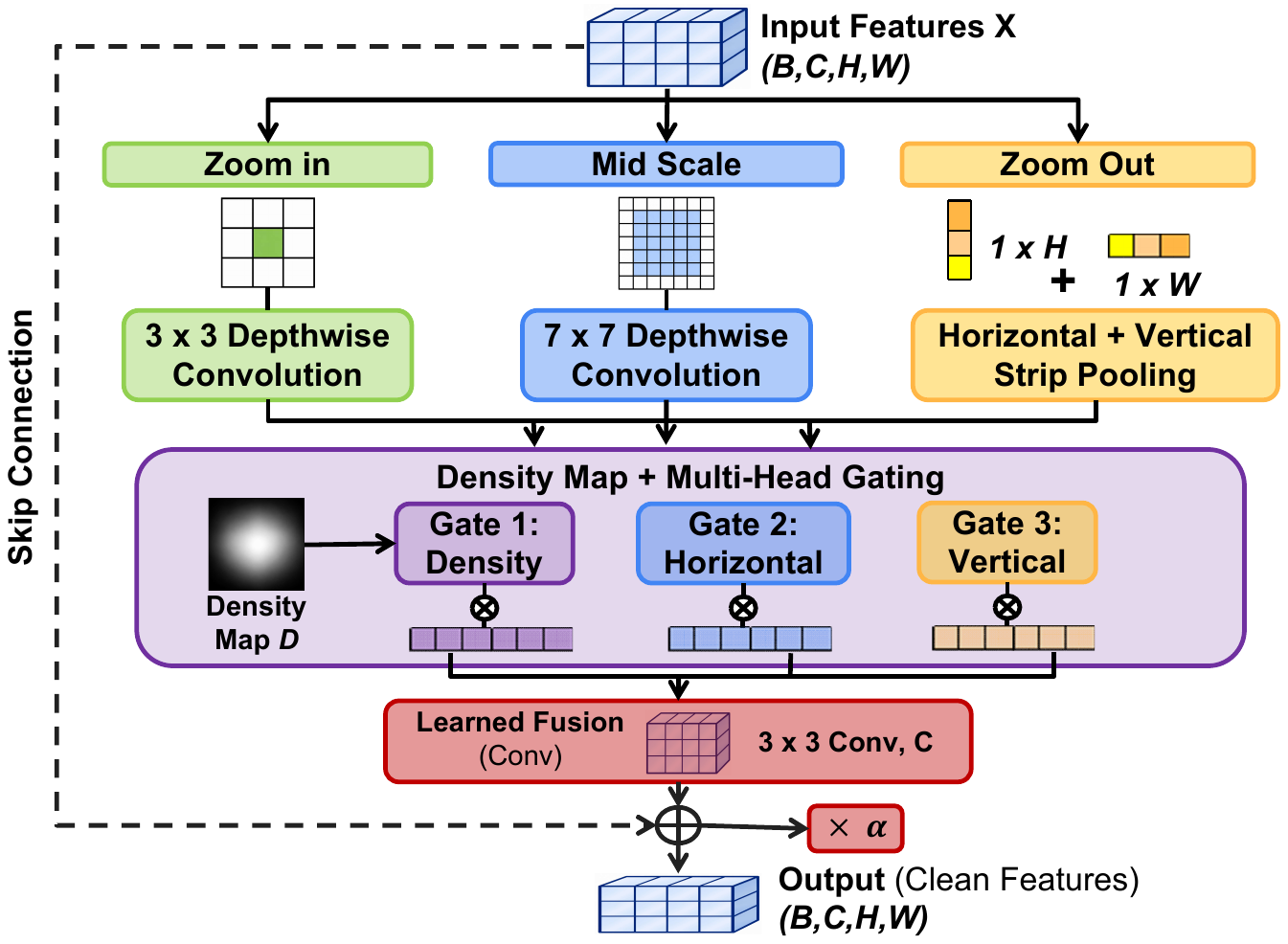}
\caption{Zoom-GLRA architecture. Three parallel branches capture
fine-scale, mid-scale, and global directional rain context; a
density-guided gating mechanism weights and fuses the branches via a
learned convolution with a scaled residual connection.}
\end{figure}

\subsubsection{DCMLP-Site Adapters}

As a secondary protocol, we substitute Directional, Deformable, and Dynamic Multi-Dilation adapters into DCMLP's dilated-convolution pathway rather than GLRA's local kernels. GLRA remains unchanged, and we use the same frozen-backbone training procedure from Section~\ref{sec:fba}. This tests whether FBA effectiveness depends on the adaptation site.

\section{Experiments}

\textbf{Experimental Setup}. Our primary experiments use pretrained RAINet as the frozen backbone. We evaluated FBA on the synthetic deraining benchmarks Rain100L and Rain100H~\cite{rain100l}, together with the composite-degradation CDD11 dataset \cite{guo2024onerestoreuniversalrestorationframework}, whose degradations are synthesized onto clean images. Rain100L contains light streaks, whereas Rain100H contains dense overlapping rain.

Unless otherwise stated, RAINet experiments used an 80/20 train-validation split with a fixed random seed of 66, and the checkpoint with the highest validation PSNR was selected for testing. Performance was evaluated using PSNR, SSIM, and LPIPS. The pretrained RAINet backbone contains 2.7M parameters across 20 IDBs. Under FBA, only the substituted adapter parameters (26K--722K) were optimized. RAINet experiments were implemented in PyTorch using a single NVIDIA H100 GPU (80 GB), 16 CPU cores, and 240 GB system memory. Adapters were initialized from the epoch-80 RAINet checkpoint trained on Rain100L and subsequently trained for 100 epochs (approximately 920 steps per epoch) with a batch size of 4, using Adam with a learning rate of $10^{-4}$ and $64\times64$ patches. Data augmentation consisted of random paired crops and horizontal flips ($p=0.5$). PSNR and SSIM were computed in RGB for RAINet and on the luminance (Y) channel for OneRestore (Tables 2 and 6).

\subsection{Evaluation of Frozen-Backbone Adaptation}

We first evaluate the proposed FBA protocol on Rain100L by replacing the recurring local feature-extraction component of the GLRA module while keeping the remainder of the pretrained RAINet backbone frozen. Table~\ref{tab:glra_frozen_results} summarizes the quantitative results.

\begin{figure*}[h]
\centering
\scriptsize
\setlength{\tabcolsep}{1.1pt}
\renewcommand{\arraystretch}{1.15}
\newcommand{\qimgglra}[1]{%
\includegraphics[width=0.164\textwidth,height=0.186\textwidth,keepaspectratio]{#1}%
}
\begin{tabular}{cccccc}
\textbf{Input} & \textbf{GT} & \textbf{Zoom} & \textbf{Dir.} & \textbf{Dyn.} & \textbf{Def.} \\
\qimgglra{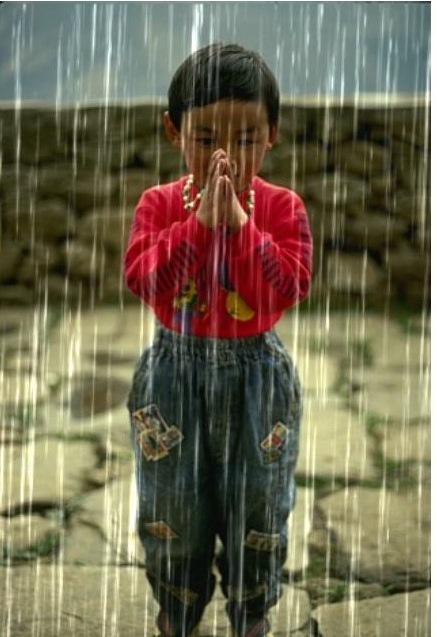} &
\qimgglra{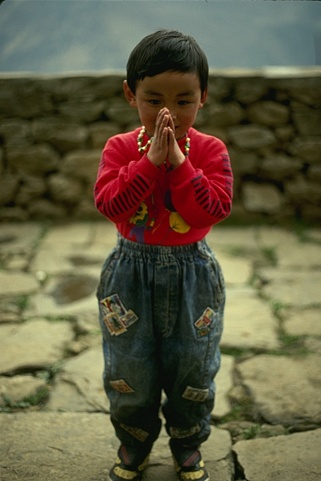} &
\qimgglra{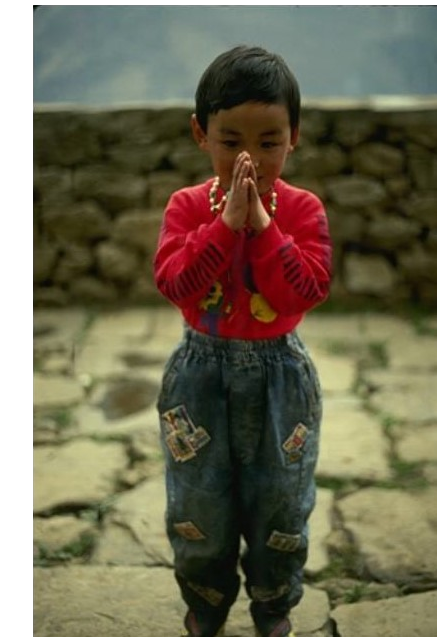} &
\qimgglra{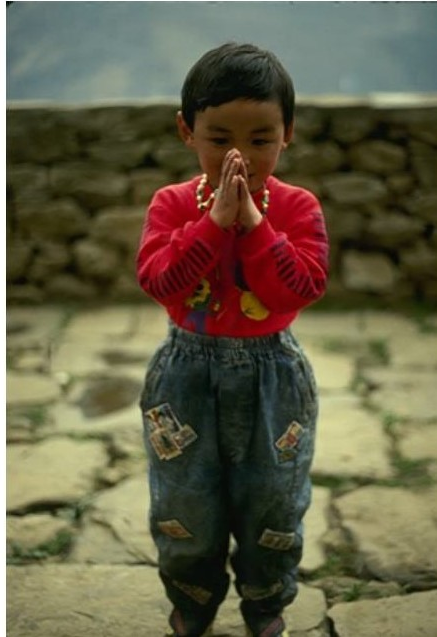} &
\qimgglra{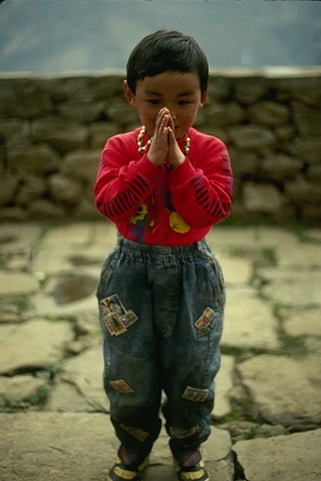} &
\qimgglra{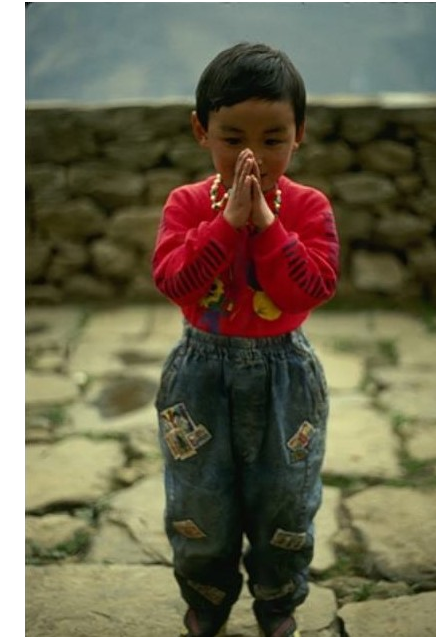} \\
\end{tabular}
\caption{Qualitative comparison of GLRA-site FBA on Rain100L. All variants use a frozen RAINet backbone; Zoom-GLRA replaces the full GLRA module, whereas the other variants adapt its local pathway.}
\label{fig:glra_qualitative}
\end{figure*}

\begin{figure*}[h]
\centering
\scriptsize
\setlength{\tabcolsep}{1.1pt}
\renewcommand{\arraystretch}{1.0}
\newcommand{\qimgcd}[1]{%
\includegraphics[width=0.1745\linewidth,height=0.1965\linewidth,keepaspectratio]{#1}}

\begin{tabular}{c|cccccc}
\textbf{Dataset}
& \textbf{Input}
& \textbf{Ground Truth}
& \textbf{Zoom}
& \textbf{Directional}
& \textbf{Dynamic}
& \textbf{Deformable} \\
\hline

\textbf{Rain100H}
& \qimgcd{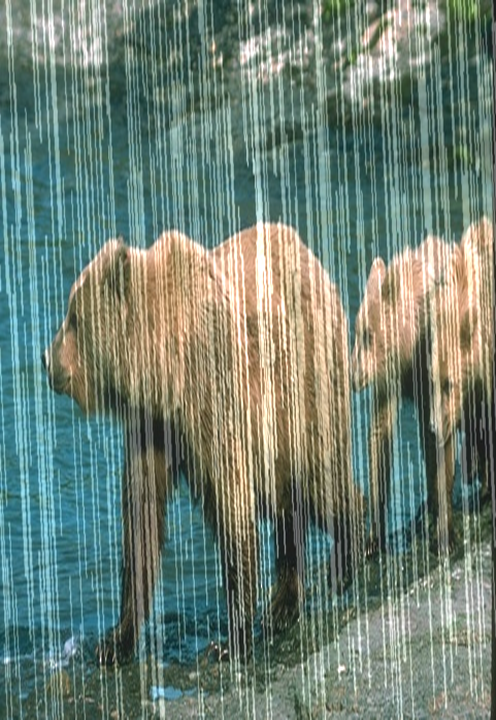}
& \qimgcd{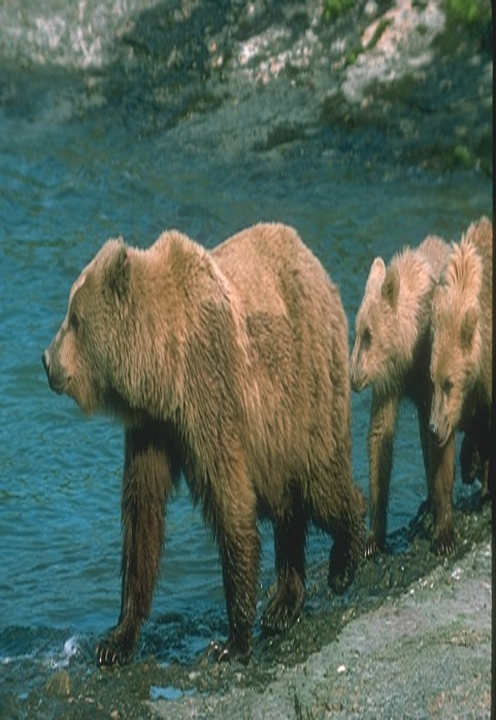}
& \qimgcd{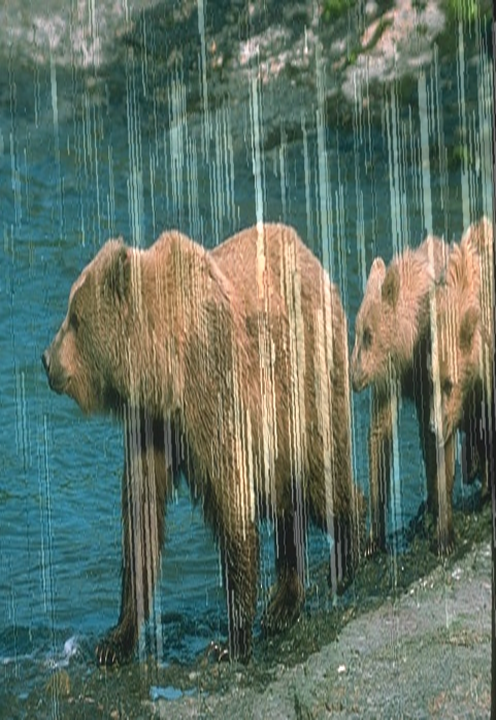}
& \qimgcd{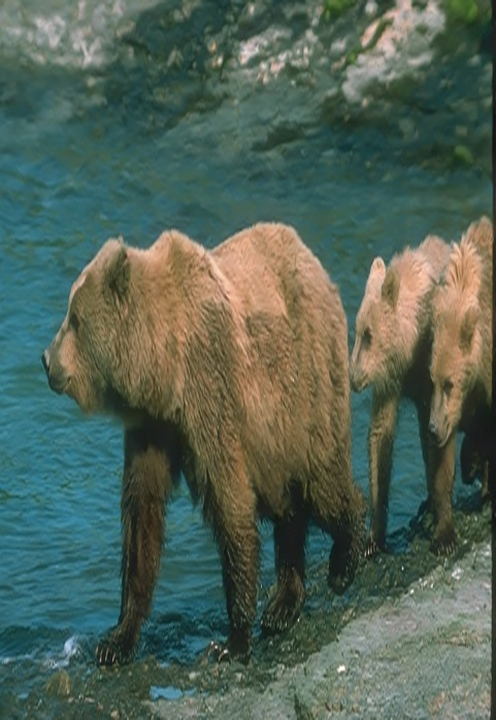}
& \qimgcd{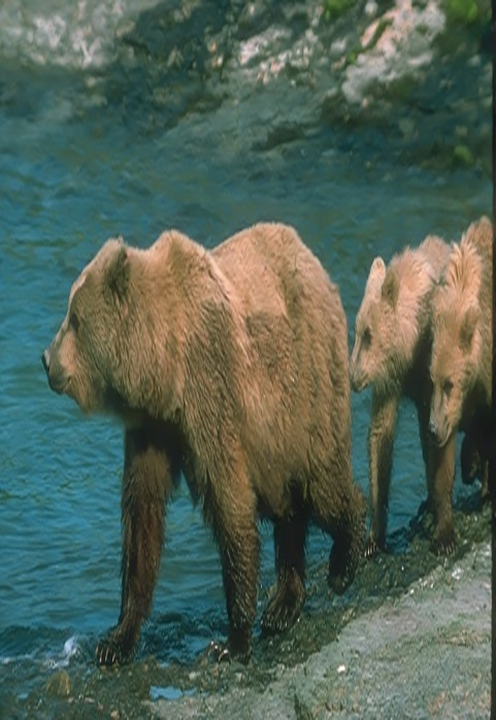}
& \qimgcd{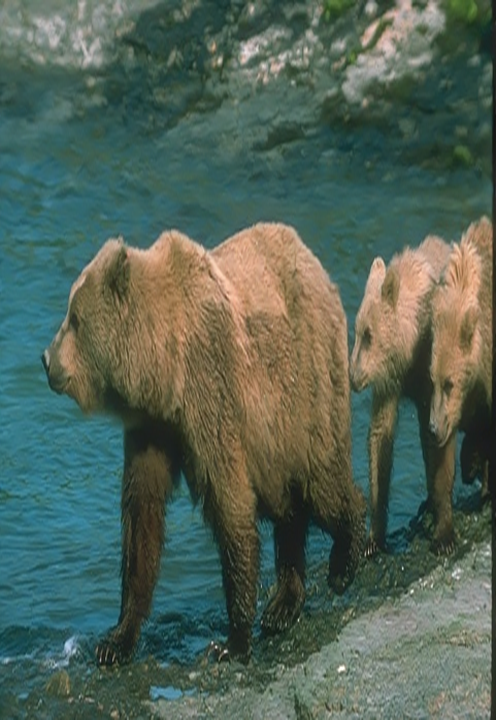}
\\[1.5mm]

\textbf{CDD11}
& \qimgcd{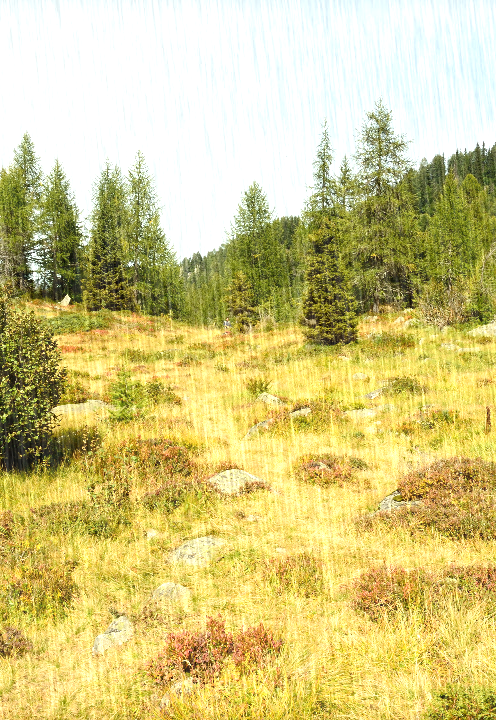}
& \qimgcd{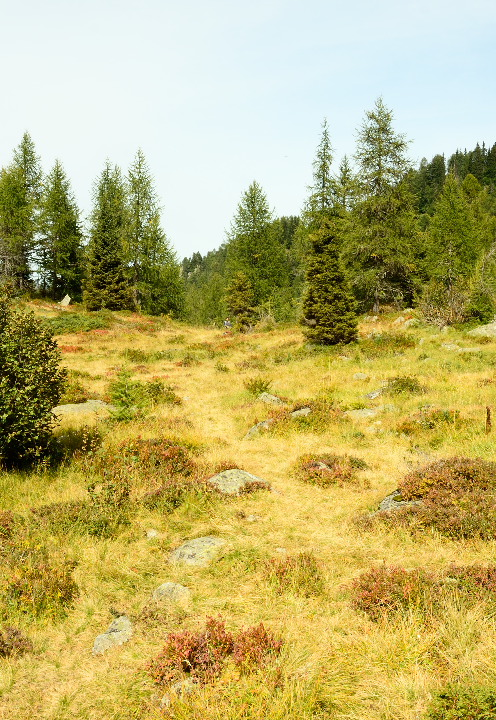}
& \qimgcd{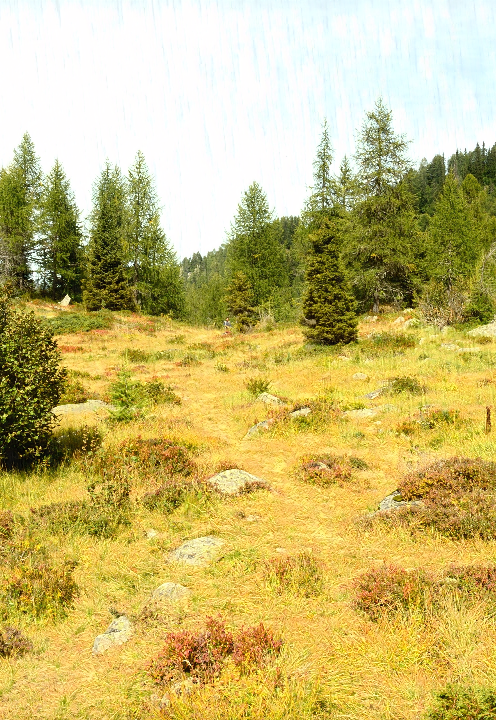}
& \qimgcd{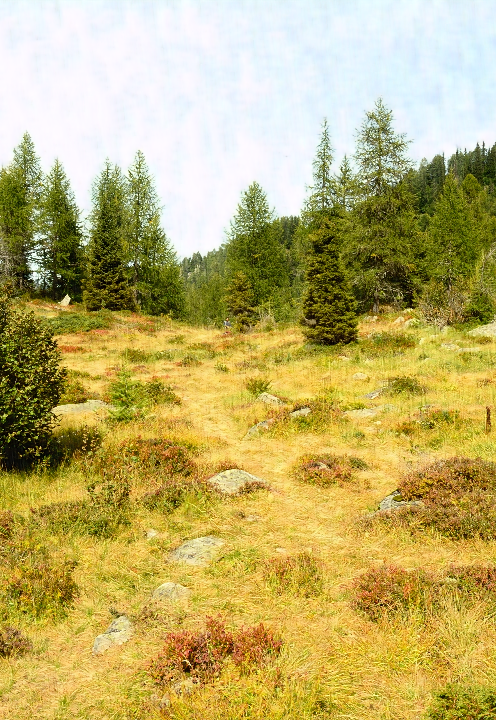}
& \qimgcd{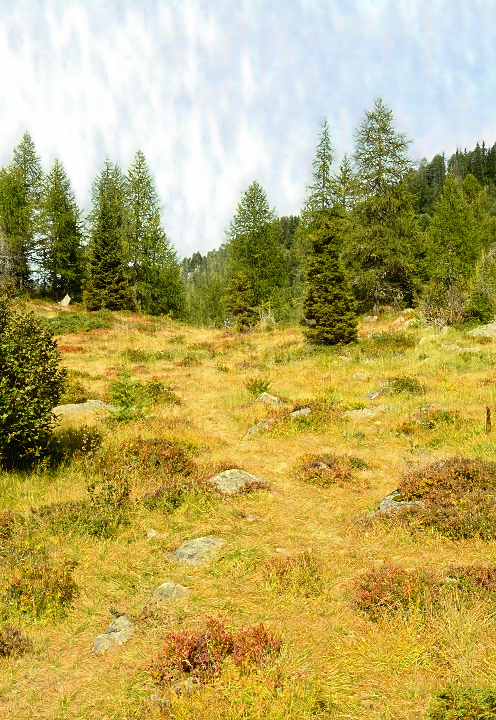}
& \qimgcd{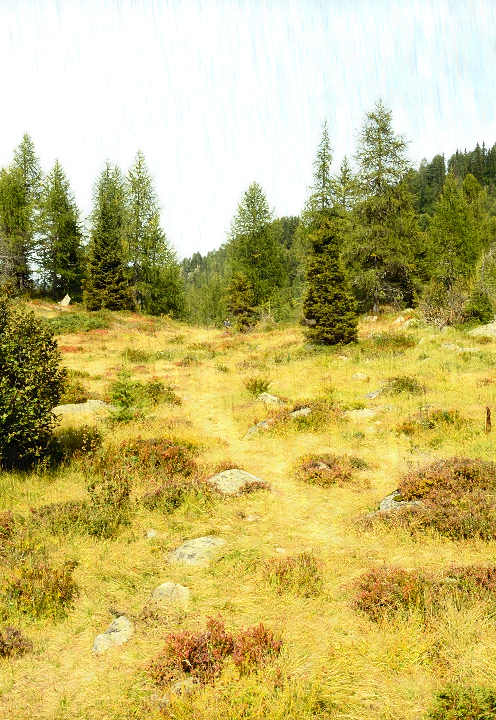}
\\

\end{tabular}

\caption{Cross-dataset qualitative comparison of GLRA-site FBA adapters on Rain100H and CDD11. All adapters use the frozen RAINet backbone; Zoom-GLRA replaces the full GLRA module.}
\label{fig:cross_dataset}
\end{figure*}

\begin{table}[t]
\centering
\caption{GLRA adaptation on Rain100L. RAINet reports total model parameters (2.7M); adapter rows report trainable parameters. Bold marks the best result per metric.}
\label{tab:glra_frozen_results}
\setlength{\tabcolsep}{3pt}
\renewcommand{\arraystretch}{1.02}
\begin{tabular}{lrrrr}
\toprule
Method & Params & PSNR$\uparrow$ & SSIM$\uparrow$ & LPIPS$\downarrow$\\
\midrule
\rowcolor{gray!12} RAINet baseline & 2.7M & 37.850 & 0.9796 & 0.01627\\
Zoom-GLRA & 96K & 36.648 & 0.9773 & \textbf{0.01072}\\
Dir-GLRA & 77K & 38.987 & 0.9828 & 0.01252\\
Dyn-GLRA & 318K & 39.043 & \textbf{0.9831} & 0.01210\\
Def-GLRA & 219K & \textbf{39.052} & \textbf{0.9831} & 0.01261\\
\bottomrule
\end{tabular}
\end{table}

Directional, Dynamic Multi-Dilation, and Deformable adapters all outperform the evaluated pretrained RAINet baseline despite optimizing only a small fraction of the backbone parameters. The three adapters perform comparably: they lie within 0.07\,dB PSNR of each other, a margin we do not consider meaningful given that each result comes from a single training run. Deformable adaptation obtains the highest PSNR, improving it from 37.85 dB to 39.05 dB while updating only 219K parameters, but the 77K-parameter Directional adapter achieves nearly the same gain (38.99 dB) at roughly a third of the cost. Zoom-GLRA improves perceptual quality (LPIPS) but not reconstruction fidelity, suggesting that multi-scale processing alone is insufficient under the proposed FBA protocol. We note that the baseline is the fixed pretrained checkpoint, whereas each adapter receives additional training on Rain100L; part of the absolute gain may therefore stem from this additional optimization rather than from adapter design alone. This caveat does not affect comparisons between the GLRA-site adapters, which share the same training schedule; a no-adapter baseline trained for the same extra epochs is left for future work.

Figure~\ref{fig:glra_qualitative} provides representative qualitative comparisons on Rain100L. Consistent with the quantitative results, the Directional, Dynamic, and Deformable adapters remove most rain streaks while preserving fine background structures, whereas Zoom-GLRA leaves more residual rain despite achieving the lowest LPIPS.

\paragraph{Exploratory OneRestore validation.}
We additionally test the adapter families on OneRestore initialized from the released Rain1200 checkpoint. In contrast to RAINet component substitution, the frozen OneRestore experiments insert trainable branches at the FFN depthwise-convolution sites of ten transformer blocks. Table~\ref{tab:onerestore} separates this setting from end-to-end fine-tuning; the regimes are not matched controls. The end-to-end baseline has the highest PSNR (34.56 dB), while Zoom-FFN is strongest among the frozen variants (33.04 dB). The unchanged frozen checkpoint was not evaluated, and trainable FBA adapter parameter counts are not reported, limiting cross-backbone conclusions.

\begin{table*}[t]
\centering
\caption{Exploratory OneRestore results on Rain100L from a Rain1200-pretrained initialization. E2E: end-to-end fine-tuning; Frozen: inserted FFN adapter branches with pretrained weights fixed. Parameter counts are in millions; Frozen params count the frozen backbone plus inserted adapters. OneRestore SSIM is measured as SSIM-Y, unlike the RAINet SSIM in Tables~\ref{tab:glra_frozen_results}-\ref{tab:zeroshot}. The unchanged frozen checkpoint was not evaluated.}
\label{tab:onerestore}
\setlength{\tabcolsep}{6pt}
\renewcommand{\arraystretch}{1.02}
\scalebox{0.99}{
\begin{tabular}{lcrrrrrrr}
\toprule
& \multicolumn{4}{c}{End-to-end fine-tuning} & \multicolumn{4}{c}{Frozen backbone + inserted adapters}\\
\cmidrule(lr){2-5}\cmidrule(lr){6-9}
Method & E2E params & PSNR$\uparrow$ & SSIM-Y$\uparrow$ & LPIPS$\downarrow$ & Frozen params & PSNR$\uparrow$ & SSIM-Y$\uparrow$ & LPIPS$\downarrow$\\
\midrule
\rowcolor{gray!12} OneRestore baseline & 5.98M & \textbf{34.56} & \textbf{0.9587} & 0.0426 & -- & -- & -- & --\\
Def-FFN & 6.65M & 34.47 & 0.9563 & \textbf{0.0422} & 7.32M & 32.58 & 0.9387 & 0.0744\\
Dir-FFN & 6.04M & 34.25 & 0.9550 & 0.0441 & 6.11M & 32.16 & 0.9335 & 0.0843\\
Zoom-FFN & 10.53M & 34.25 & 0.9553 & 0.0434 & 6.48M & \textbf{33.04} & \textbf{0.9432} & \textbf{0.0665}\\
Dyn-FFN & 8.25M & 34.23 & 0.9547 & 0.0443 & 6.22M & 32.42 & 0.9366 & 0.0794\\
\bottomrule
\end{tabular}}
\end{table*}

\subsection{Zero-Shot Cross-Dataset Evaluation}

To evaluate the generalization of the proposed FBA protocol, we directly apply the Rain100L-trained adapters to the unseen Rain100H and CDD11 datasets without further training. Quantitative results are summarized in Table~\ref{tab:zeroshot}, while representative qualitative examples are shown in Figure~\ref{fig:cross_dataset}.

\begin{table*}[t]
\centering
\caption{Cross-dataset performance: zero-shot Rain100L-to-target transfer versus target-domain adapter training. The RAINet baseline is the unchanged 2.7M-parameter pretrained model, evaluated without target training; adapter parameter counts are trainable parameters. Best results are bolded within each protocol and dataset.}
\label{tab:zeroshot}\label{tab:native}
\setlength{\tabcolsep}{4.3pt}
\renewcommand{\arraystretch}{1.04}
\scalebox{0.99}{
\begin{tabular}{lrrrrrrr}
\toprule
& & \multicolumn{3}{c}{Rain100H} & \multicolumn{3}{c}{CDD11}\\
\cmidrule(lr){3-5}\cmidrule(lr){6-8}
Method & Params & PSNR$\uparrow$ & SSIM$\uparrow$ & LPIPS$\downarrow$ & PSNR$\uparrow$ & SSIM$\uparrow$ & LPIPS$\downarrow$\\
\midrule
\multicolumn{8}{l}{\textit{Zero-shot transfer (Rain100L-trained adapters)}}\\
\rowcolor{gray!12} RAINet baseline & 2.7M$^\dagger$ & 17.160 & \textbf{0.5251} & \textbf{0.4476} & 23.331 & 0.8983 & 0.1078\\
Zoom-GLRA & 96K & 15.372 & 0.4707 & 0.5054 & 23.989 & 0.9054 & 0.1000\\
Dir-GLRA & 77K & 17.211 & 0.4605 & 0.5371 & \textbf{24.617} & \textbf{0.9168} & \textbf{0.0883}\\
Dyn-GLRA & 318K & \textbf{17.707} & 0.5035 & 0.4767 & 24.460 & 0.9069 & 0.1056\\
Def-GLRA & 219K & 17.104 & 0.5138 & 0.4718 & 24.568 & 0.9118 & 0.0948\\
\midrule
\multicolumn{8}{l}{\textit{Target-domain training (no matched unchanged RAINet control reported)}}\\
Zoom-GLRA & 96K & \textbf{23.014} & \textbf{0.7476} & \textbf{0.2817} & 24.603 & \textbf{0.9150} & \textbf{0.0876}\\
Dir-GLRA & 77K & 16.653 & 0.4647 & 0.5190 & 24.404 & 0.9083 & 0.0992\\
Dyn-GLRA & 318K & 17.759 & 0.5240 & 0.4600 & \textbf{24.983} & 0.9106 & 0.0898\\
Def-GLRA & 219K & 16.590 & 0.4933 & 0.5029 & 24.220 & 0.8959 & 0.0947\\
\bottomrule
\multicolumn{8}{l}{\footnotesize $^\dagger$Total parameters; all other counts are trainable adapter parameters.}
\end{tabular}}
\end{table*}

On Rain100H, Dynamic achieved the highest PSNR (17.707 dB) and Deformable the highest SSIM among the adapters (0.5138); however, every adapter has lower SSIM and higher LPIPS than the unmodified baseline (\eg, Directional reduces SSIM from 0.5251 to 0.4605 and raises LPIPS from 0.4476 to 0.5371). Adapters fitted to sparse Rain100L streaks can therefore reduce robustness to dense, overlapping rain. On the composite-degradation CDD11 dataset, by contrast, every adapter improves on the baseline across all three metrics, with Directional adaptation achieving the strongest overall performance. These results demonstrate that zero-shot transfer under FBA is distribution-dependent: it helps when the target degradations resemble the source and can hurt under severe shift. This motivates dataset-specific adaptation.

\subsection{Target-Domain Adaptation}

We next train adapters directly on each target dataset. Table~\ref{tab:native} summarizes the performance of the GLRA-site adapters under dataset-specific adaptation on Rain100H and CDD11.

Compared with the zero-shot setting, target-domain adaptation improves the best achievable result on both datasets, but not uniformly across adapters. On Rain100H, Zoom-GLRA achieved the strongest overall performance, improving from 15.37 dB zero-shot to 23.01 dB and substantially outperforming the remaining adapters across all three metrics. Dynamic improves only marginally (17.71 to 17.76 dB), while Directional (17.21 to 16.65 dB) and Deformable (17.10 to 16.59 dB) score lower than in the zero-shot setting. Zoom-GLRA is the only adapter that replaces the entire GLRA module, including its global strip-pooling pathway and attention mask. The local-pathway adapters must instead operate through a global pathway and attention fusion that remain frozen at their sparse-rain (Rain100L) values, which limits how far they can adapt to dense, overlapping rain. The same reasoning explains why Zoom-GLRA is the weakest adapter on Rain100L, where the pretrained global pathway is already well suited and replacing it costs fidelity. We present this as an interpretation consistent with our results rather than a tested causal claim. On CDD11, Dynamic achieved the highest PSNR, whereas Zoom-GLRA produced the best SSIM and LPIPS, indicating superior structural preservation and perceptual quality. Even the best adapter remains well below the performance of fully trained models on Rain100H, indicating that a lightweight adapter on a backbone frozen on sparse rain cannot fully recover what end-to-end retraining achieves under severe distribution shift. No single adapter dominates across target datasets.

\subsection{Adaptation Site Analysis}

We compare adaptation at the GLRA local feature-extraction pathway and the DCMLP dilated-convolution pathway. Quantitative results on Rain100L are presented in Table~\ref{tab:adaptation_sites}.

\begin{table}[t]
\centering
\caption{Comparison of GLRA- and DCMLP-site adaptation on Rain100L.}
\label{tab:adaptation_sites}
\small
\setlength{\tabcolsep}{4pt}
\renewcommand{\arraystretch}{1.08}
\scalebox{0.825}{
\begin{tabular}{llcccc}
\toprule
\textbf{Adapter} & \textbf{Site} & \textbf{Params} &
\textbf{PSNR $\uparrow$} &
\textbf{SSIM $\uparrow$} &
\textbf{LPIPS $\downarrow$} \\
\midrule
Directional & GLRA  & 77K  & 38.987 & 0.9828 & 0.01252 \\
Directional & DCMLP & 77K  & 38.045 & 0.9804 & 0.01490 \\
\midrule
Dynamic & GLRA  & 318K & 39.043 & \textbf{0.9831} & \textbf{0.01210} \\
Dynamic & DCMLP & 722K & 38.205 & 0.9806 & 0.01440 \\
\midrule
Deformable & GLRA  & 219K & \textbf{39.052} & \textbf{0.9831} & 0.01261 \\
Deformable & DCMLP & 219K & 38.215 & 0.9809 & 0.01400 \\
\bottomrule
\end{tabular}}
\end{table}

Across all evaluated adapters, substituting the GLRA local feature-extraction module consistently produced larger performance gains than replacing the DCMLP reconstruction module. The performance gap was particularly evident for the Dynamic adapter, which improved PSNR from 38.205 dB to 39.043 dB while simultaneously reducing LPIPS from 0.01440 to 0.01210. These results indicate that the GLRA feature-extraction stage is a more effective adaptation site than the downstream DCMLP module, suggesting that improving early rain-aware representations has a greater impact on restoration quality than modifying later reconstruction layers.

\subsection{Attention and Fusion Adapters}

Next we evaluated alternative strip-fusion strategies and attention mechanisms in GLRA's global pathway. Quantitative results are summarized in Table~\ref{tab:attention_fusion}.

\begin{table}[h]
\centering
\caption{Attention and fusion adapter evaluation under the proposed FBA protocol.}
\label{tab:attention_fusion}
\small
\setlength{\tabcolsep}{4pt}
\renewcommand{\arraystretch}{1.08}
\scalebox{0.805}{
\begin{tabular}{llcccc}
\toprule
\textbf{Dataset} & \textbf{Method} & \textbf{Params} &
\textbf{PSNR $\uparrow$} &
\textbf{SSIM $\uparrow$} &
\textbf{LPIPS $\downarrow$} \\
\midrule

\multicolumn{6}{l}{\textit{Strip Fusion}}\\

Rain100L & Multiplicative & 320K & 34.469 & 0.9586 & 0.0454 \\
Rain100L & Additive & 320K & 36.112 & \textbf{0.9724} & 0.0260 \\
Rain100L & Concatenation & 320K & 35.995 & 0.9697 & 0.1240 \\
Rain100L & Gated & 320K & \textbf{36.229} & 0.9711 & \textbf{0.0254} \\

Rain100H & Multiplicative & 320K & 14.940 & 0.4870 & 0.4940 \\
Rain100H & Additive & 320K & 15.400 & 0.5090 & 0.4720 \\
Rain100H & Concatenation & 320K & 15.640 & 0.5240 & 0.4610 \\
Rain100H & Gated & 320K & 15.510 & 0.5150 & 0.4670 \\
Rain100H & \textbf{Residual Gated} & \textbf{320K} & \textbf{15.877} & \textbf{0.5287} & \textbf{0.4554} \\

CDD11 & Multiplicative & 320K & 24.090 & 0.8786 & 0.1779 \\
CDD11 & Additive & 320K & 24.283 & 0.8826 & 0.1758 \\
CDD11 & Concatenation & 320K & 24.312 & \textbf{0.8840} & 0.1733 \\
CDD11 & \textbf{Gated} & \textbf{320K} & \textbf{24.366} & 0.8838 & \textbf{0.1726} \\
CDD11 & Residual Gated & 320K & 24.320 & 0.8810 & 0.1752 \\

\midrule

\multicolumn{6}{l}{\textit{Attention Mechanism Swaps}}\\

Rain100L & Channel Attention & 40K & 32.729 & 0.9390 & 0.0818 \\
Rain100L & Self-Attention & 240K & 33.409 & 0.9482 & 0.0626 \\
Rain100L & \textbf{Swin-Style} & \textbf{160K} & \textbf{34.866} & \textbf{0.9622} & \textbf{0.0367} \\

Rain100H & Channel Attention & 40K & 15.448 & 0.4812 & 0.4994 \\
Rain100H & Self-Attention & 240K & 15.784 & 0.5065 & 0.4719 \\
Rain100H & \textbf{Swin-Style} & \textbf{160K} & \textbf{16.406} & \textbf{0.5404} & \textbf{0.4373} \\

CDD11 & Channel Attention & 40K & \textbf{25.046} & \textbf{0.8838} & 0.1816 \\
CDD11 & Self-Attention & 240K & 24.504 & 0.8673 & 0.2001 \\
CDD11 & Swin-Style & 160K & 24.887 & 0.8817 & \textbf{0.1814} \\

\bottomrule
\end{tabular}}
\end{table}

\subsubsection{Strip Fusion}

Learnable strip-fusion strategies outperformed the retrained multiplicative formulation in PSNR. Gated fusion achieved the strongest performance on Rain100L, while Residual Gated fusion produced the best overall results on Rain100H. On CDD11, Gated fusion achieved the highest PSNR and lowest LPIPS, whereas Concatenation produced the highest SSIM. These results suggest that learnable fusion can improve feature aggregation, with the preferred strategy varying by dataset.

\subsubsection{Attention Mechanism Swaps}

Replacing strip pooling with generic attention mechanisms did not surpass the best convolutional adapters introduced earlier. Among the evaluated alternatives, Swin-style window attention consistently achieved the highest PSNR on Rain100L and Rain100H while also producing the lowest LPIPS. On CDD11, Channel Attention obtained the highest PSNR and SSIM, whereas Swin-style attention achieved the lowest LPIPS. Despite these improvements over standard self-attention, none of the attention mechanisms matched the performance of the best GLRA-site convolutional adapters, suggesting that explicitly modeling local rain geometry remains more effective than replacing the strip-pooling pathway with generic attention.

\begin{table}[h]
\footnotesize
\centering
\caption{Quantitative evaluation of frozen backbone adapter (FBA) embedding variants compared to the zero-shot OneRestore baseline on the Rain100H and CDD-11 datasets.}
\label{tab:onerestore_transfer_results_frozen_single}
\begin{tabular}{llrrr}
\toprule
Dataset & Method & PSNR-Y$\uparrow$ & SSIM-Y$\uparrow$ & LPIPS$\downarrow$ \\
\midrule
Rain100H & Zero-shot & 14.1355 & 0.3748 & 0.5833 \\
Rain100H & FBA Dynamic & 15.8232 & 0.4434 & 0.5199 \\
Rain100H & FBA Directional & 15.9314 & 0.4506 & 0.5126 \\
Rain100H & FBA Deformable & 15.9146 & 0.4472 & 0.5155 \\
Rain100H & FBA Zoom & \textbf{18.5889} & \textbf{0.5699} & \textbf{0.4227} \\
\midrule
CDD-11 & Zero-shot & 25.2485 & 0.8478 & 0.2033 \\
CDD-11 & FBA Dynamic & 26.9938 & 0.8840 & 0.1894 \\
CDD-11 & FBA Directional & 26.9400 & 0.8879 & 0.1864 \\
CDD-11 & FBA Deformable & \textbf{27.0789} & 0.8852 & 0.1867 \\
CDD-11 & FBA Zoom & 25.8985 & \textbf{0.9117} & \textbf{0.1374} \\
\bottomrule
\end{tabular}
\end{table}

\section{Conclusion}
We studied Frozen-Backbone Adaptation (FBA) for pretrained deraining networks, primarily through controlled component substitutions in RAINet. On Rain100L, the best GLRA-site adapter improved PSNR from 37.85 to 39.05 dB while training 219K parameters, and GLRA-site substitutions consistently outperformed corresponding DCMLP-site substitutions. Cross-dataset results show that gains depend on the degradation distribution: zero-shot transfer improves CDD11 but does not consistently improve dense-rain Rain100H, while target-domain training particularly benefits Zoom-GLRA on Rain100H. Exploratory OneRestore experiments extend the architectural scope but use adapter insertion and a different training protocol, precluding direct comparison. Limitations include single-run evaluations, synthetic benchmarks, and the absence of matched frozen controls for OneRestore.

\balance

{
    \small
    \bibliographystyle{ieeenat_fullname}
    \bibliography{bib/references}
}

\clearpage
\nobalance
\appendix
\section*{\Large Appendix}

This appendix provides additional quantitative results, qualitative comparisons, and implementation details omitted from the main text due to space limitations. It includes comprehensive ablation summaries, extended visual comparisons, and supporting experiments for Frozen-Backbone Adaptation (FBA).

\section{Additional Experimental Details}

All models were implemented in PyTorch using RAINet as the pretrained backbone. Unless otherwise stated, each adapter was trained using an 80/20 train-validation split with random seed 66, and the checkpoint with the highest validation PSNR was selected for testing. PSNR and SSIM are reported on the luminance channel, and LPIPS is reported as a perceptual similarity metric. Higher PSNR and SSIM are better, while lower LPIPS is better. The RAINet backbone contains approximately 2.7M parameters across 20 Image Decomposition Blocks (IDBs). Under FBA, only the substituted adapter parameters are optimized while the remaining backbone parameters are frozen.

\section{Complete Quantitative Summary}

Table~\ref{tab:supp_unified_summary} summarizes the quantitative results used throughout the main text and this appendix. The table separates in-domain Rain100L evaluation, zero-shot cross-dataset transfer, target-domain adaptation, adaptation-site analysis, and attention/fusion ablations.

\begin{table*}[h]
\centering
\caption{Unified quantitative summary of the evaluated FBA settings. Higher PSNR and SSIM indicate better reconstruction quality; lower LPIPS indicates better perceptual similarity.}
\label{tab:supp_unified_summary}
\small
\setlength{\tabcolsep}{6pt}
\renewcommand{\arraystretch}{1.08}
\begin{tabular}{llcccc}
\toprule
\textbf{Setting} & \textbf{Method} & \textbf{Params} &
\textbf{PSNR $\uparrow$} &
\textbf{SSIM $\uparrow$} &
\textbf{LPIPS $\downarrow$} \\
\midrule

\multicolumn{6}{l}{\textit{Rain100L In-Domain GLRA-Site FBA}}\\
Rain100L & RAINet Baseline & 2.7M & 37.850 & 0.9796 & 0.01627 \\
Rain100L & ZoomGLRA & 96K & 36.648 & 0.9773 & \textbf{0.01072} \\
Rain100L & Directional & 77K & 38.987 & 0.9828 & 0.01252 \\
Rain100L & Dynamic & 318K & 39.043 & \textbf{0.9831} & 0.01210 \\
Rain100L & Deformable & 219K & \textbf{39.052} & \textbf{0.9831} & 0.01261 \\
\midrule

\multicolumn{6}{l}{\textit{Rain100L DCMLP-Site FBA}}\\
Rain100L & Directional DCMLP & 77K & 38.045 & 0.9804 & 0.01490 \\
Rain100L & Dynamic DCMLP & 722K & 38.205 & 0.9806 & 0.01440 \\
Rain100L & Deformable DCMLP & 219K & 38.215 & 0.9809 & 0.01400 \\
\midrule

\multicolumn{6}{l}{\textit{Rain100L End-to-End Convolutional Ablations}}\\
Rain100L & Directional & 26K & 37.779 & 0.9793 & 0.0160 \\
Rain100L & Deformable & 28K & 37.698 & 0.9786 & 0.0175 \\
Rain100L & Dynamic & 31K & 37.996 & 0.9797 & 0.0150 \\
\midrule

\multicolumn{6}{l}{\textit{Zero-Shot Cross-Dataset Evaluation using Rain100L-Trained Checkpoints}}\\
Rain100H & RAINet Baseline & 2.7M & 17.160 & \textbf{0.5251} & \textbf{0.4476} \\
Rain100H & ZoomGLRA & 96K & 15.372 & 0.4707 & 0.5054 \\
Rain100H & Directional & 77K & 17.211 & 0.4605 & 0.5371 \\
Rain100H & Dynamic & 318K & \textbf{17.707} & 0.5035 & 0.4767 \\
Rain100H & Deformable & 219K & 17.104 & 0.5138 & 0.4718 \\
CDD11 & RAINet Baseline & 2.7M & 23.331 & 0.8983 & 0.1078 \\
CDD11 & ZoomGLRA & 96K & 23.989 & 0.9054 & 0.1000 \\
CDD11 & Directional & 77K & \textbf{24.617} & \textbf{0.9168} & \textbf{0.0883} \\
CDD11 & Dynamic & 318K & 24.460 & 0.9069 & 0.1056 \\
CDD11 & Deformable & 219K & 24.568 & 0.9118 & 0.0948 \\
\midrule

\multicolumn{6}{l}{\textit{Target-Domain Adaptation}}\\
Rain100H & ZoomGLRA & 96K & \textbf{23.014} & \textbf{0.7476} & \textbf{0.2817} \\
Rain100H & Directional & 77K & 16.653 & 0.4647 & 0.5190 \\
Rain100H & Dynamic & 318K & 17.759 & 0.5240 & 0.4600 \\
Rain100H & Deformable & 219K & 16.590 & 0.4933 & 0.5029 \\
CDD11 & ZoomGLRA & 96K & 24.603 & \textbf{0.9150} & \textbf{0.0876} \\
CDD11 & Directional & 77K & 24.404 & 0.9083 & 0.0992 \\
CDD11 & Dynamic & 318K & \textbf{24.983} & 0.9106 & 0.0898 \\
CDD11 & Deformable & 219K & 24.220 & 0.8959 & 0.0947 \\
\bottomrule
\end{tabular}
\end{table*}

\section{Additional Results for Attention and Fusion Adapters}
This section reports the complete results for the attention and strip-fusion experiments described in the main text. Unlike the convolutional adapters, these variants modify the global pathway of the GLRA module while leaving the local feature-extraction pathway unchanged. The results provide additional evidence that learnable fusion strategies and window-based attention improve over simpler alternatives, although they do not surpass the strongest convolutional adapters. Table~\ref{tab:supp_attention_fusion} provides the complete attention and strip-fusion results referenced in the main text.

\begin{table*}[h]
\centering
\caption{Complete attention and strip-fusion adapter evaluation under FBA.}
\label{tab:supp_attention_fusion}
\small
\setlength{\tabcolsep}{6pt}
\renewcommand{\arraystretch}{1.08}
\begin{tabular}{llcccc}
\toprule
\textbf{Dataset} & \textbf{Method} & \textbf{Params} &
\textbf{PSNR $\uparrow$} &
\textbf{SSIM $\uparrow$} &
\textbf{LPIPS $\downarrow$} \\
\midrule

\multicolumn{6}{l}{\textit{Strip Fusion}}\\
Rain100L & Concatenation & 320K & 35.995 & 0.9697 & 0.1240 \\
Rain100L & Gated & 320K & \textbf{36.229} & \textbf{0.9711} & \textbf{0.0254} \\
Rain100H & Multiplicative & 320K & 14.940 & 0.4870 & 0.4940 \\
Rain100H & Additive & 320K & 15.400 & 0.5090 & 0.4720 \\
Rain100H & Concatenation & 320K & 15.640 & 0.5240 & 0.4610 \\
Rain100H & Gated & 320K & 15.510 & 0.5150 & 0.4670 \\
Rain100H & Residual Gated & 320K & \textbf{15.877} & \textbf{0.5287} & \textbf{0.4554} \\
CDD11 & Multiplicative & 320K & 24.090 & 0.8786 & 0.1779 \\
CDD11 & Additive & 320K & 24.283 & 0.8826 & 0.1758 \\
CDD11 & Concatenation & 320K & 24.312 & \textbf{0.8840} & 0.1733 \\
CDD11 & Gated & 320K & \textbf{24.366} & 0.8838 & \textbf{0.1726} \\
CDD11 & Residual Gated & 320K & 24.320 & 0.8810 & 0.1752 \\
\midrule

\multicolumn{6}{l}{\textit{Attention Mechanism Swaps}}\\
Rain100L & Channel Attention & 40K & 32.729 & 0.9390 & 0.0818 \\
Rain100L & Self-Attention & 240K & 33.409 & 0.9482 & 0.0626 \\
Rain100L & Swin-Style & 160K & \textbf{34.866} & \textbf{0.9622} & \textbf{0.0367} \\
Rain100H & Channel Attention & 40K & 15.448 & 0.4812 & 0.4994 \\
Rain100H & Self-Attention & 240K & 15.784 & 0.5065 & 0.4719 \\
Rain100H & Swin-Style & 160K & \textbf{16.406} & \textbf{0.5404} & \textbf{0.4373} \\
CDD11 & Channel Attention & 40K & \textbf{25.046} & \textbf{0.8838} & 0.1816 \\
CDD11 & Self-Attention & 240K & 24.504 & 0.8673 & 0.2001 \\
CDD11 & Swin-Style & 160K & 24.887 & 0.8817 & \textbf{0.1814} \\
\bottomrule
\end{tabular}
\end{table*}

\section{Additional Qualitative Comparisons}

\begin{figure*}[t]
\centering
\small
\setlength{\tabcolsep}{1.1pt}
\renewcommand{\arraystretch}{1.15}

\newcommand{\qimg}[1]{%
\includegraphics[width=0.072\textwidth,height=0.105\textwidth,keepaspectratio]{#1}%
}

\begin{tabular}{c|cccccc|cccccc}
\textbf{Dataset}
& \multicolumn{6}{c|}{\textbf{Convolution / Multi-Scale Adapters}}
& \multicolumn{6}{c}{\textbf{Attention / Fusion Adapters}} \\

& \textbf{In.} & \textbf{GT} & \textbf{Dir.} & \textbf{Zoom} & \textbf{Dyn.} & \textbf{Def.}
& \textbf{In.} & \textbf{GT} & \textbf{Concat} & \textbf{Gated} & \textbf{Add.} & \textbf{Mult.} \\
\hline

\textbf{Rain100L}
& \qimg{Figures/rain100l_glra_input.png}
& \qimg{Figures/008.png}
& \qimg{Figures/rain100l_glra_directional.png}
& \qimg{Figures/rain100l_glra_zoom.png}
& \qimg{Figures/rain100l_glra_dynamic.png}
& \qimg{Figures/rain100l_glra_deformable.png}

& \qimg{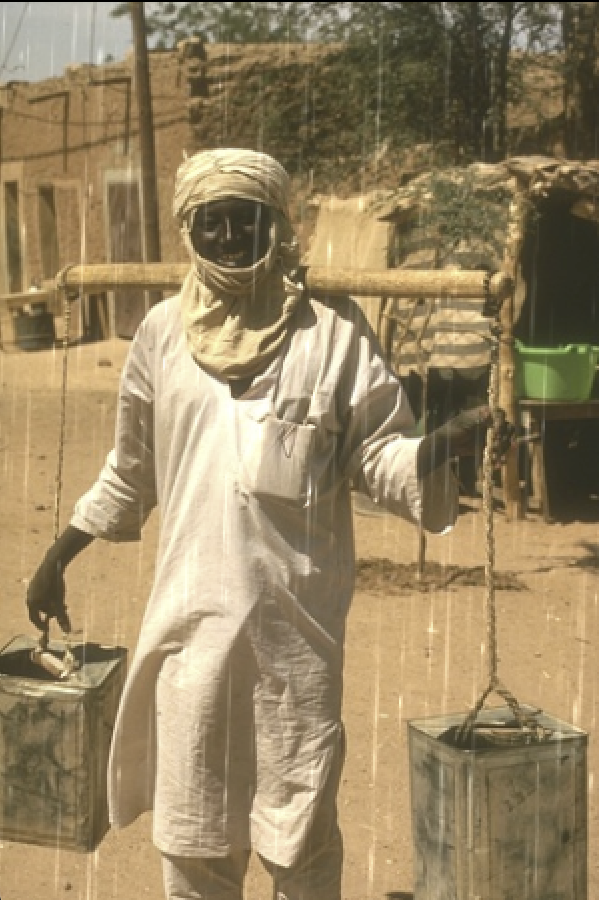}
& \qimg{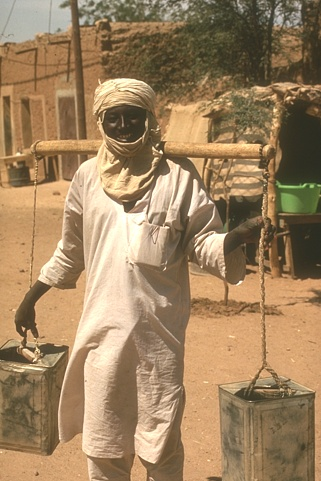}
& \qimg{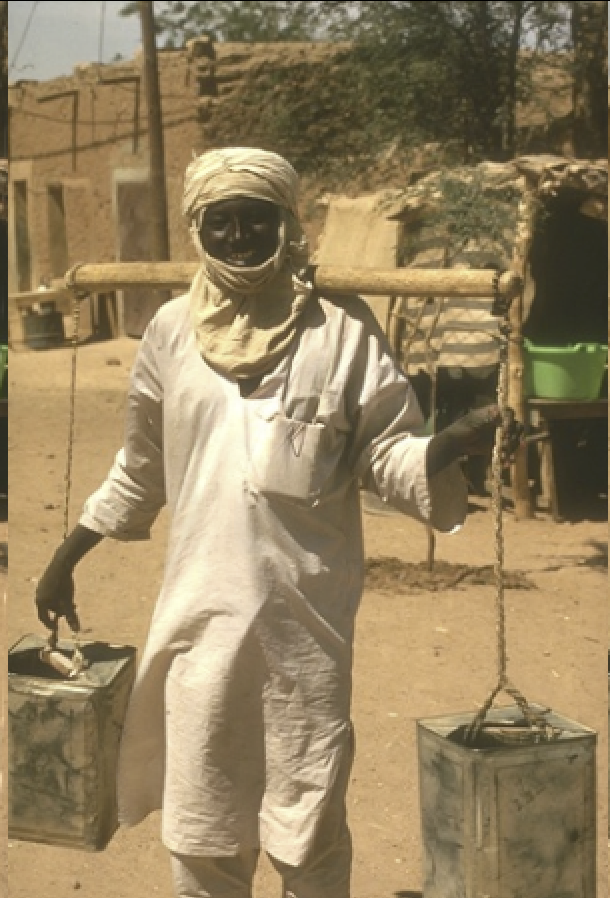}
& \qimg{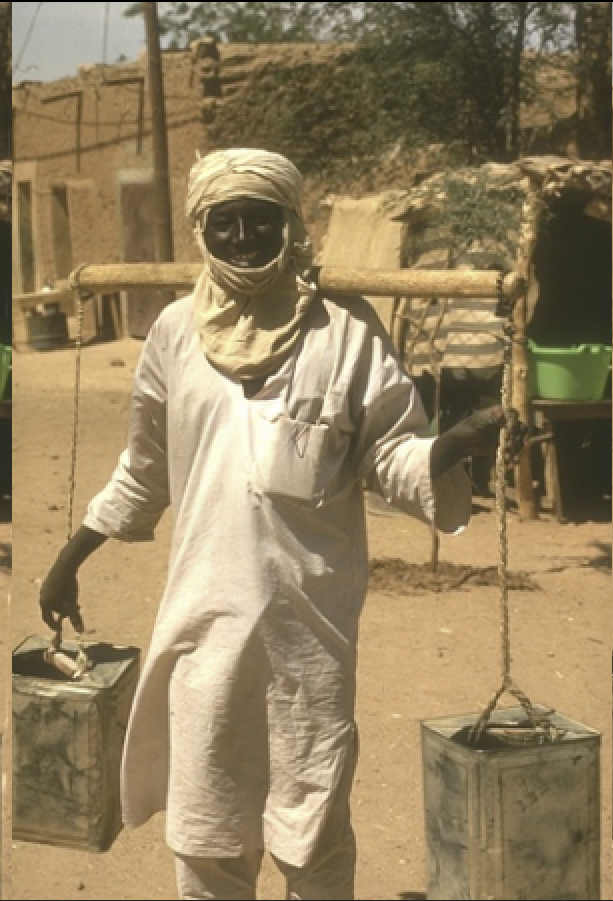}
& \qimg{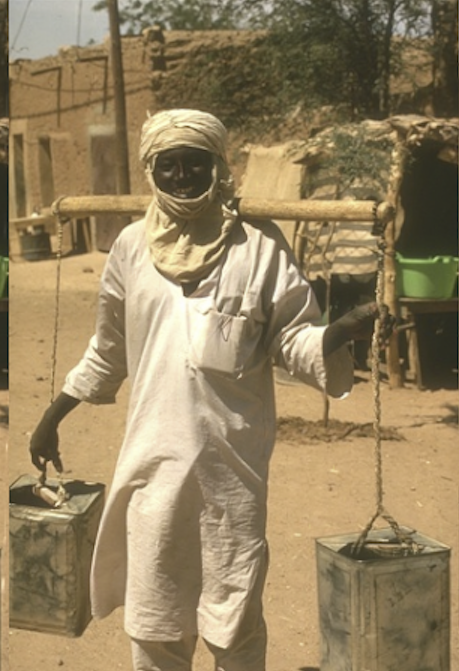}
& \qimg{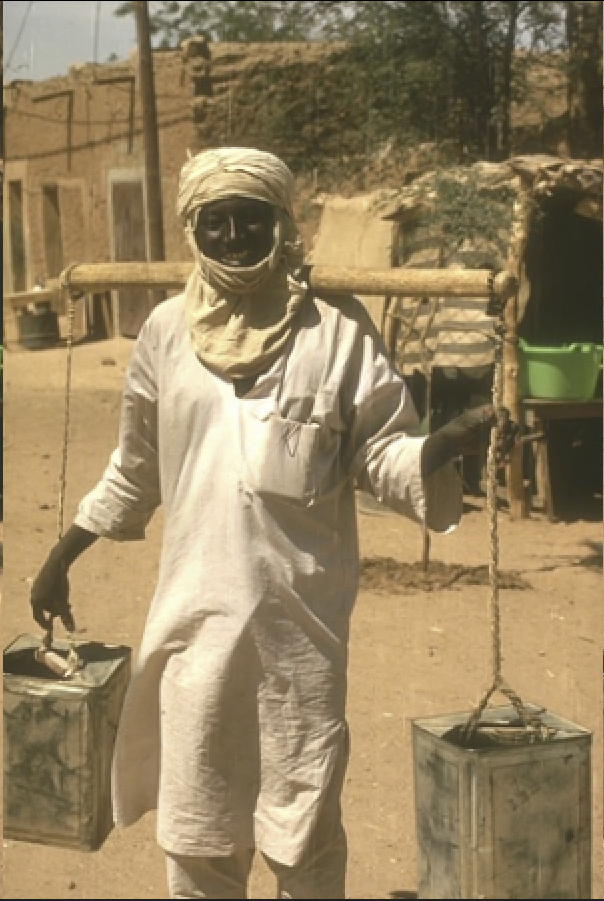}
\\[1.5mm]

\textbf{Rain100H}
& \qimg{Figures/rain100h_conv_input_squeezed.png}
& \qimg{Figures/rain100h_conv_gt_squeezed_v2.png}
& \qimg{Figures/rain100h_conv_directional_squeezed_v2.png}
& \qimg{Figures/rain100h_conv_zoom_squeezed.png}
& \qimg{Figures/rain100h_conv_dynamic_squeezed_v2.png}
& \qimg{Figures/rain100h_conv_deformable_squeezed_v2.png}

& \qimg{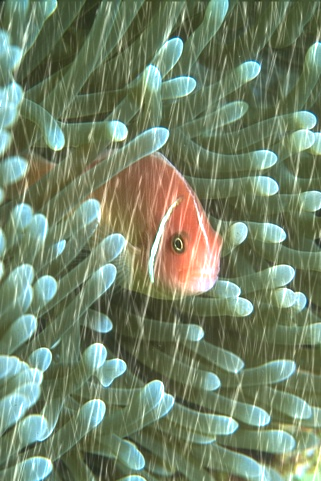}
& \qimg{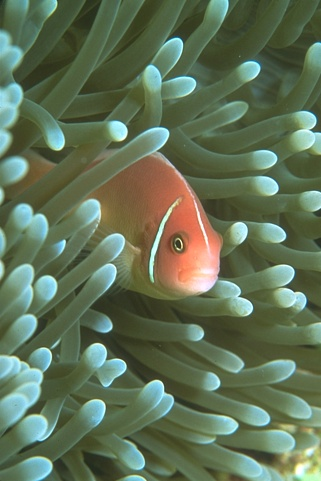}
& \qimg{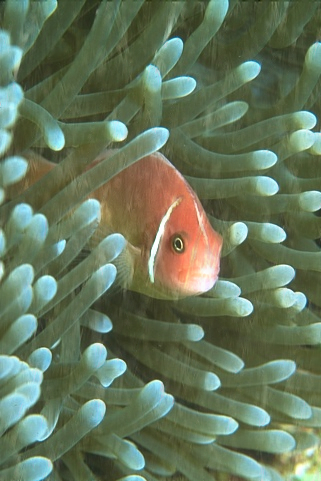}
& \qimg{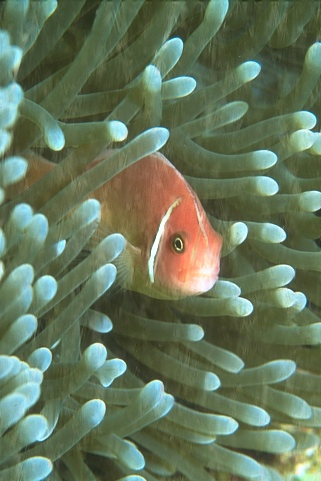}
& \qimg{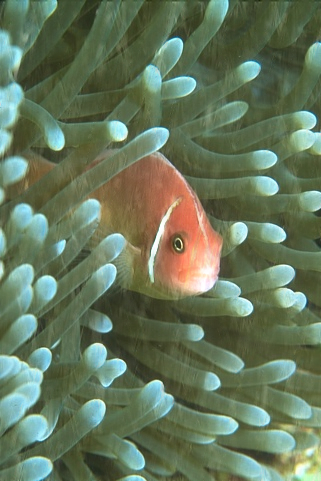}
& \qimg{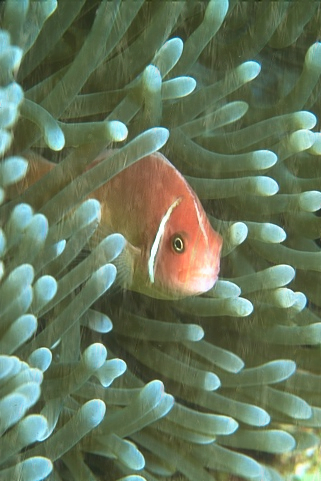}
\\[1.5mm]

\textbf{CDD11}
& \qimg{Figures/cdd11_conv_input_vertical.png}
& \qimg{Figures/cdd11_conv_gt_vertical.png}
& \qimg{Figures/cdd11_conv_directional_vertical.png}
& \qimg{Figures/cdd11_conv_zoom_vertical.png}
& \qimg{Figures/cdd11_conv_dynamic_vertical.png}
& \qimg{Figures/cdd11_conv_deformable_vertical.png}

& \qimg{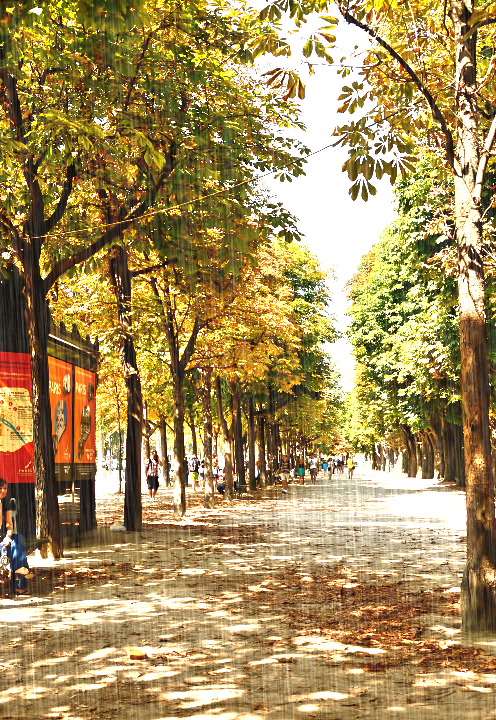}
& \qimg{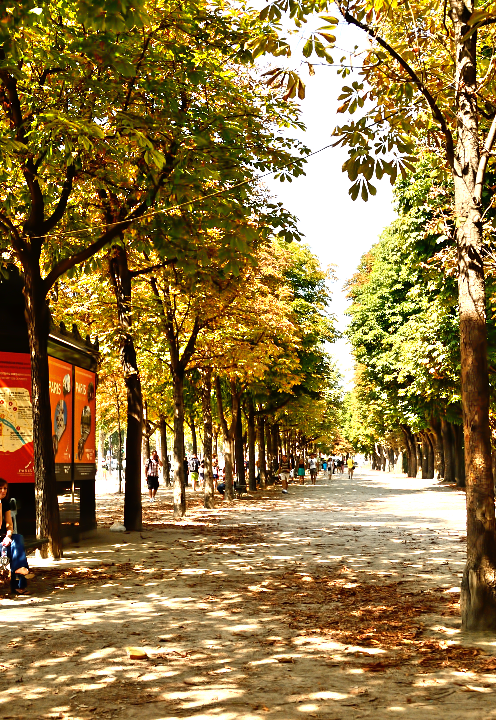}
& \qimg{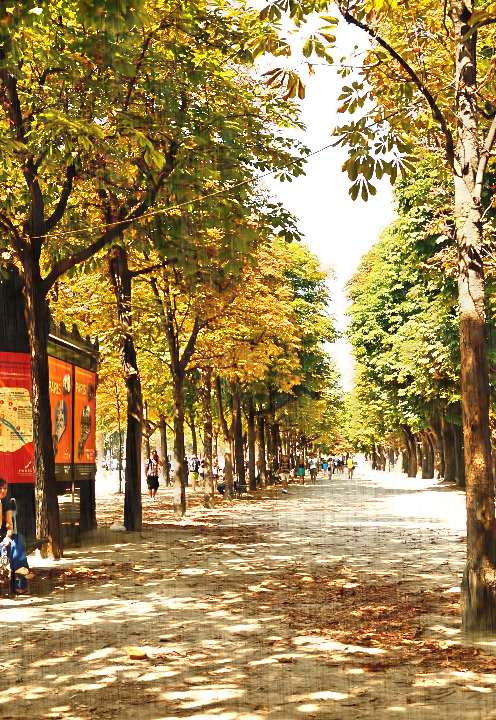}
& \qimg{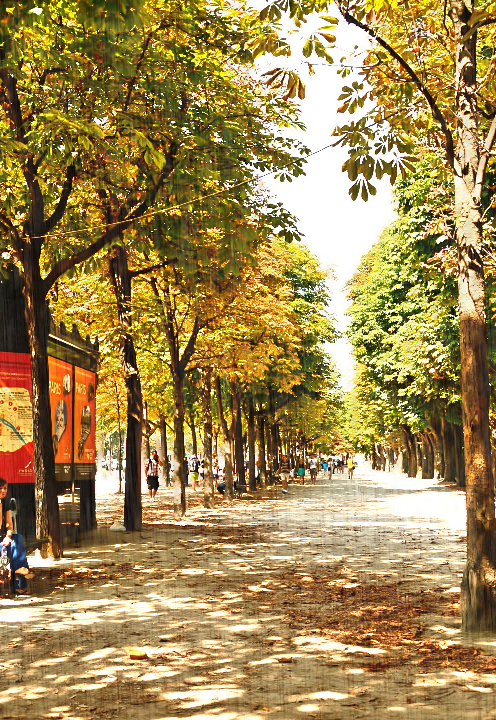}
& \qimg{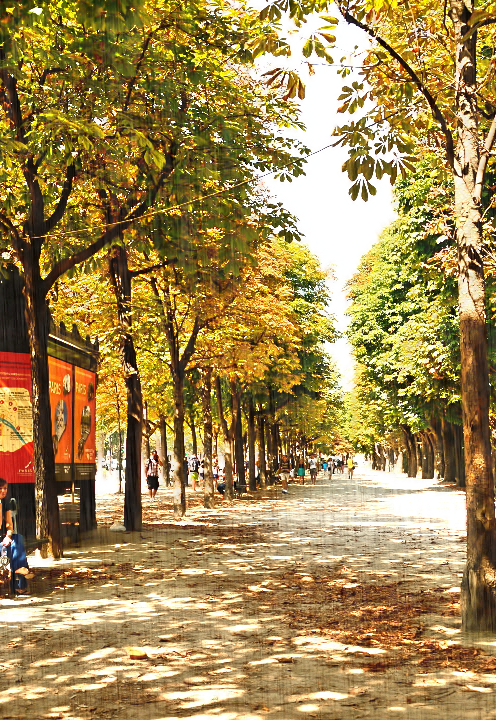}
& \qimg{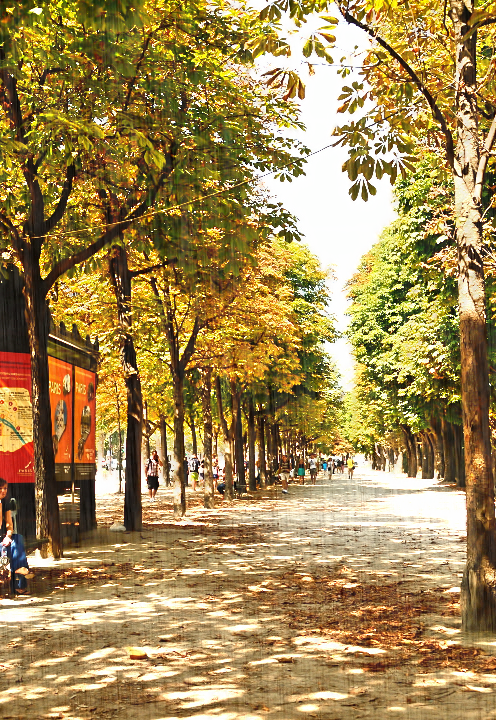}
\\

\end{tabular}

\caption{Unified qualitative comparison across datasets and adapter families. Rows correspond to Rain100L, Rain100H, and CDD11. Each row shows the rainy input, ground truth, and representative outputs from convolutional, multi-scale, attention, and fusion adapters.}
\label{fig:supp_unified_qualitative}
\end{figure*}

Figure~\ref{fig:supp_unified_qualitative} provides representative qualitative comparisons across all evaluated datasets and adapter families. The examples complement the quantitative evaluations in Tables~\ref{tab:supp_unified_summary} and~\ref{tab:supp_attention_fusion} by illustrating the visual differences between convolutional, multi-scale, attention, and fusion adapters under both synthetic and real-world rain conditions.

\section{Additional Qualitative Results}

\subsection{End-to-End Convolutional Ablations}
\begin{figure*}[t]
\centering
\includegraphics[width=\linewidth]{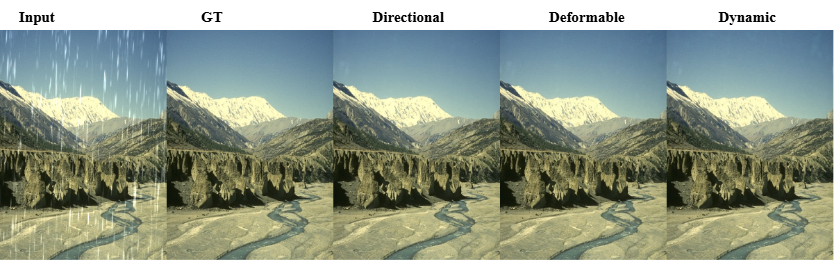}
\caption{Qualitative comparison of the end-to-end convolutional ablations on Rain100L. From left to right: rainy input, ground truth, Directional, Deformable, and Dynamic.}
\label{fig:e2e_qualitative}
\end{figure*}

For completeness, Figure~\ref{fig:e2e_qualitative} presents representative qualitative results for the end-to-end convolutional ablation study. Unlike the proposed FBA protocol, these models were trained by optimizing the entire network. The figure provides a visual reference for comparison with the frozen-backbone experiments discussed in the main text.

\subsection{Frozen DCMLP Adaptation}
\begin{figure*}[t]
\centering
\includegraphics[width=\linewidth]{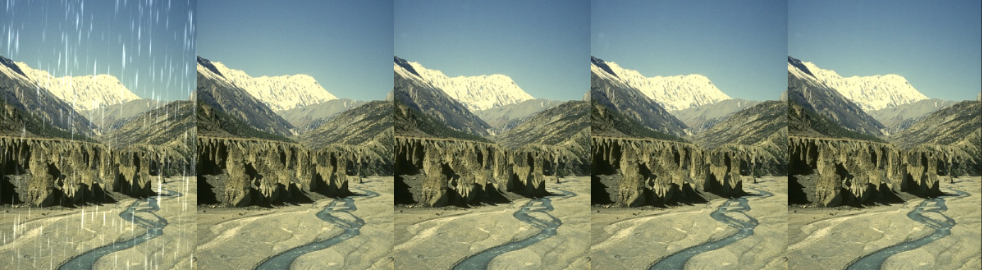}
\caption{Qualitative comparison of DCMLP-site frozen-backbone adaptation on Rain100L. From left to right: rainy input, ground truth, Directional, Deformable, and Dynamic.}
\label{fig:dcmlp_frozen_qualitative}
\end{figure*}

Figure~\ref{fig:dcmlp_frozen_qualitative} illustrates qualitative results obtained when FBA is applied to the DCMLP reconstruction module instead of the GLRA local feature-extraction pathway. Consistent with the quantitative findings in the main text, adapting the GLRA module generally produces cleaner rain removal and better preservation of fine image structures than adapting the DCMLP module.

\section{Adaptation Site Analysis}
The proposed FBA protocol can be applied to different recurring components within the pretrained RAINet backbone. Table~\ref{tab:supp_sites} reports the complete quantitative comparison between GLRA-site and DCMLP-site adaptation on Rain100L. Across all evaluated adapter types, adapting the GLRA local feature-extraction pathway consistently provides larger improvements than adapting the DCMLP reconstruction module, supporting the choice of GLRA as the primary adaptation site in the main text.
\begin{table*}[t]
\centering
\caption{Comparison of GLRA- and DCMLP-site adaptation on Rain100L.}
\label{tab:supp_sites}
\small
\setlength{\tabcolsep}{8pt}
\renewcommand{\arraystretch}{1.18}
\begin{tabular}{llcccc}
\toprule
Adapter & Site & Params & PSNR & SSIM & LPIPS\\
\midrule
Directional & GLRA & 77K & 38.987 & 0.9828 & 0.01252\\
Directional & DCMLP & 77K & 38.045 & 0.9804 & 0.01490\\
\midrule
Dynamic & GLRA & 318K & 39.043 & 0.9831 &  \textbf{0.01210}\\
Dynamic & DCMLP & 722K & 38.205 & 0.9806 & 0.01440\\
\midrule
Deformable & GLRA & 219K & \textbf{39.052} & \textbf{0.9831} &0.01261\\
Deformable & DCMLP & 219K & 38.215 & 0.9809 & 0.01400\\
\bottomrule
\end{tabular}
\end{table*}

\begin{figure*}[t]
\centering
\includegraphics[width=\linewidth]{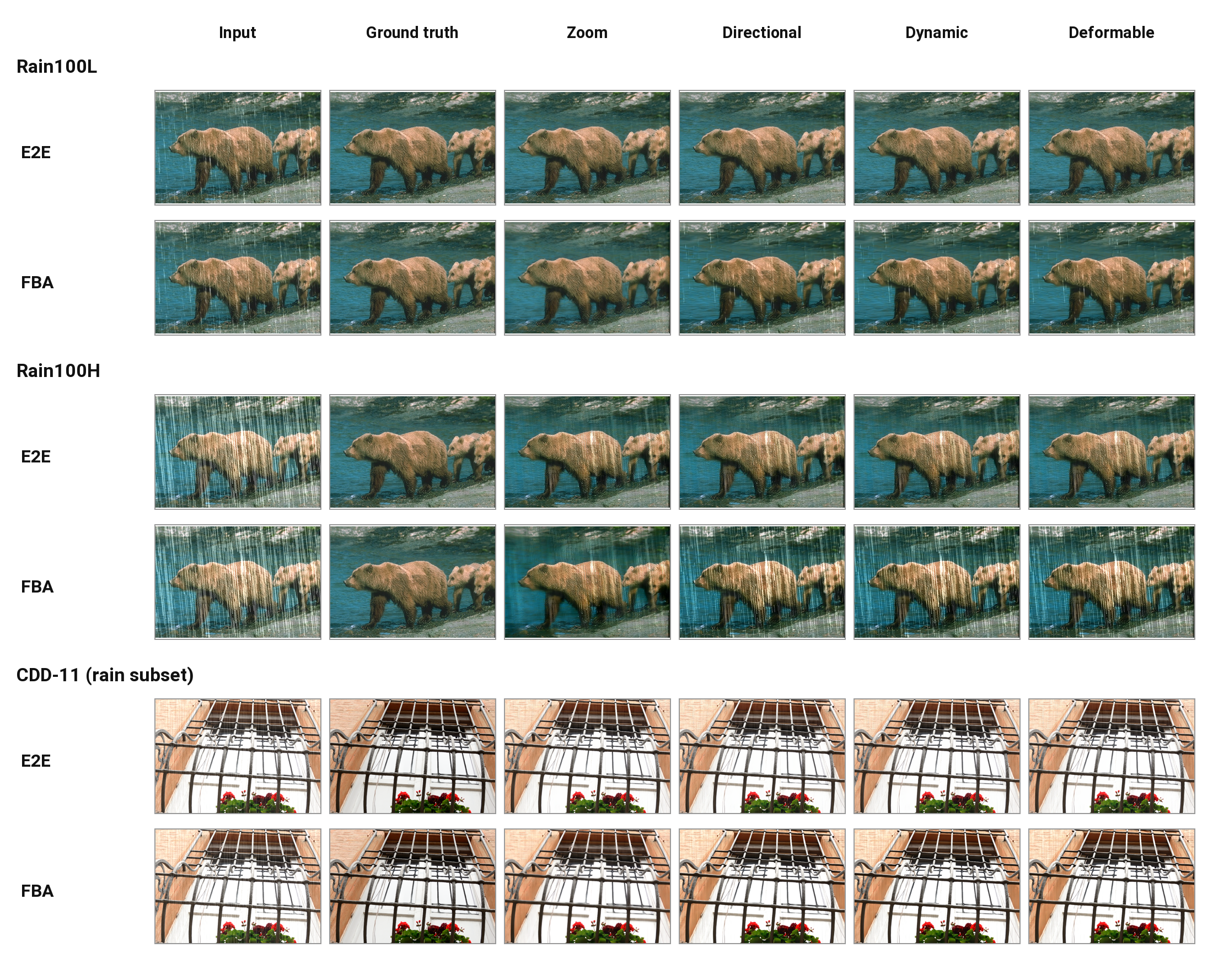}
\caption{Qualitative comparison of OneRestore adapters on Rain100L, Rain100H, and the rain subset of CDD-11. E2E denotes end-to-end fine-tuning and FBA denotes frozen-backbone adaptation. For each dataset, the same rainy input and ground truth are shown alongside outputs from the Zoom, Directional, Dynamic, and Deformable adapters.}
\label{fig:1restore_qualitative}
\end{figure*}

\section*{AI Tool Usage Disclosure}

Large language models (Claude and ChatGPT) were used for language editing and code debugging. All experiments, analyses, scientific interpretations, and conclusions were performed and verified by the authors.

\end{document}